\documentclass[preprint,12pt]{elsarticle}
\pdfoutput=1

\usepackage[a4paper,margin=24mm]{geometry}
\usepackage{amsmath,amssymb,amsthm}
\usepackage{array}
\usepackage{bm}
\usepackage{booktabs}
\usepackage{graphicx}
\usepackage{url}
\usepackage[hypertexnames=false,colorlinks=true,linkcolor=blue,citecolor=blue,urlcolor=blue]{hyperref}
\journal{Preprint}

\biboptions{sort&compress}

\newtheorem{proposition}{Proposition}
\theoremstyle{definition}
\newtheorem{procedure}{Procedure}

\newenvironment{tablenotes}{%
  \par\vspace{3pt}\begin{minipage}{\linewidth}\footnotesize\setlength{\parindent}{0pt}%
}{%
  \end{minipage}\par%
}
\newcommand{\tnote}[1]{\par#1}

\newcommand{\mat}[1]{\boldsymbol{#1}}
\newcommand{\Pdot}{\dot{\boldsymbol{P}}}
\newcommand{\Aphys}{\boldsymbol{A}_{\mathrm{phys}}}
\newcommand{\Bphys}{\boldsymbol{B}_{\mathrm{phys}}}
\newcommand{\Aref}{\boldsymbol{A}_{\mathrm{ref}}}
\newcommand{\Bref}{\boldsymbol{B}_{\mathrm{ref}}}
\newcommand{\RP}{\boldsymbol{R}_{P}}
\newcommand{\fro}[1]{\|#1\|_{\mathrm{F}}}
\newcommand{\sci}[2]{\ensuremath{#1\times10^{#2}}}
\newcommand{\inv}{\ensuremath{\mathrm{s}^{-1}}}

\begin{document}

\begin{frontmatter}

\title{Post-linearization physical-state realization for constrained rigid--flexible multibody systems at moving operating points}

\author[1]{Zhiwen Xiao\corref{cor1}}
\ead{xiaozw21@tsinghua.org.cn}
\author[1]{Gexue Ren}

\cortext[cor1]{Corresponding author.}

\affiliation[1]{organization={School of Aerospace Engineering, Tsinghua University},
            city={Beijing},
            postcode={100084},
            country={China}}

\begin{abstract}
Multibody solvers linearize constrained rigid--flexible systems in independent states selected by numerical pivoting or tangent-space orthogonalization. At moving operating points of rolling vehicles or spinning rotorcraft, state transformations vary along the trajectory, so valid linearizations can report divergent frozen spectra or miss self-excited instabilities. This paper develops a post-linearization theory and executable procedure that realize exported linearizations in user-specified physical variables without modifying solver code. Compatibility conditions pair frozen-readout exports with cross-time fixed-chart transition factors and moving-readout linear time-varying (LTV) exports with direct differentiation. A row-normalized, column-equilibrated residual $\rho_{P,\infty}$ tests reduced-subspace closure invariantly under diagonal unit scaling. Complex resolvent identities, Bauer--Fike spectral bounds, and generalized multi-blade coordinate (MBC) relations quantify approximate closure and harmonic cancellation, with 17 core theorems/corollaries and 6 supporting lemmas (23 declarations) machine-checked in Lean~4/\texttt{Mathlib4}. Five implementations (INSIDES, MSC Adams 2020, MuJoCo 4.2.0, Exudyn 1.14.6, and symbolic Kane/Lagrange models) validate the approach on a rolling disk, spinning rotors ($\max|\mu|=2.311$), the IFToMM bicycle in straight motion (0--10 m/s, error $\le\sci{3.97}{-8}$ \inv\ vs.\ 22.2 \inv\ frozen drift) and steady turning ($\kappa\in[0,0.357]$ m$^{-1}$, $p=4\to 5$ re-closure $\rho_{P,\infty}\le\sci{1.50}{-5}$), segmented flexible blades ($O(k_{\mathrm{bend}}^{-1})$ decay), and a 118-state (265-coordinate, nine-element 3D Timoshenko-beam) four-loop swashplate rotorcraft, capturing $+1.83$ to $+4.30$ \inv\ ground resonance across $\Omega\in[28,54]$ rad/s (confirmed at $\Omega=28$ rad/s by nonlinear DAE integration and 8-slice piecewise-constant Periodic LTV Floquet analysis) missed by raw frozen spectra.
\end{abstract}

\begin{keyword}
constrained multibody dynamics \sep linearization \sep moving operating point \sep physical-state realization \sep closed-loop swashplate rotorcraft \sep nonholonomic vehicle dynamics
\end{keyword}

\end{frontmatter}

\section{Introduction}\label{sec:intro}

Linearized equations of motion underpin modal analysis, stability assessment, controller synthesis, and state estimation for constrained mechanisms and machines\cite{Xiao2026IJMSD,Gonzalez2017,agundezDependentCoordinatesLinearization2024}. General-purpose multibody codes linearize the differential-algebraic equations (DAEs) of motion and eliminate dependent coordinates by coordinate partitioning\cite{Wehage1982,kimQRDecompositionState1986} or tangent-space projection\cite{Masarati2009,Xiao2026IJMSD,Gerstmayr2024Exudyn}. Because independent states are chosen for numerical conditioning, their physical meaning depends on the instantaneous constraint Jacobian. At static equilibrium, admissible state choices are related by a constant invertible matrix, leaving eigenvalues and transfer functions invariant\cite{Xiao2026IJMSD}. Along steady or periodic trajectories of rolling vehicles\cite{meijaardLinearizedDynamicsEquations2007,BasuMandal2007,Escalona2008}, asymmetric shafts\cite{Friswell2010}, or rotorcraft coupling elastic airframes with spatial closed-loop swashplate linkages and flexible blades\cite{Coleman1958,Bauchau2001,cassoniRotorcraftStabilityAnalysis2024}, global or nodal coordinates trace a curve in configuration space and state transformations vary in time. Single-instant linearizations then depend on both state selection and solver readout semantics, so valid models can report divergent frozen spectra or falsely certify unstable mechanisms as stable. This paper addresses non-intrusive post-export realization in user-specified physical variables and quantitative certification of exact and approximate reduced-state closure.

Linearization methods for constrained multibody systems have been surveyed by Gonz\'alez et al.\cite{Gonzalez2017} and Ag\'undez et al.\cite{agundezDependentCoordinatesLinearization2024}. Negrut and Ortiz\cite{negrutPracticalApproachLinearization2006} formulated index-3 DAE sensitivity linearization, while Ortiz and Negrut\cite{Ortiz2006} embedded user-defined coordinates prior to linearization. Peterson et al.\cite{Peterson2015} symbolically linearized constrained Kane equations on a rolling disk. Numerical holonomic and nonholonomic formulations were validated on the benchmark bicycle\cite{garcia-agundezLinearizationApproachesGeneral2021}, extended to hydraulic machinery\cite{agundezEfficientAccurateLinearization2023}, and analyzed via hybrid symbolic--numeric partitioning\cite{pappalardoStabilityAnalysisRigid2020,pappalardoGeneralMultibodyApproach2021}, with Ag\'undez et al.\cite{agundezDependentCoordinatesLinearization2024} demonstrating the necessity of dependent-coordinate sensitivities. Because those vehicle studies placed lean and steer angles directly among the independent coordinates\cite{garcia-agundezLinearizationApproachesGeneral2021,pappalardoGeneralMultibodyApproach2021,agundezDependentCoordinatesLinearization2024}, no time-varying state map arose. Masarati\cite{Masarati2009} formulated direct eigenanalysis on constrained DAE Jacobians, followed by minimal-coordinate tangent continuation and eigensensitivity tracking\cite{zhouProjectionContinuationApproach2023,masaratiProjectionContinuationMinimal2024,Masarati2026}. Flexible multibody formulations using floating-frame reduction or three-dimensional geometrically exact/Timoshenko beams\cite{Cardona1988,Bauchau2016Validation,Zwolfer2023Absolute,Gerstmayr2024Exudyn} further introduce large stiffness spreads and kinematic loops. Our prior formulation in our in-house C++ constrained multibody solver INSIDES\cite{Xiao2026IJMSD} achieved robust DAE linearization with redundant and nonholonomic constraints, yet restricted spectral interpretation to static equilibria.

Two mechanical domains expose complementary facets of moving-point realization. First, the benchmark bicycle of Meijaard et al.\cite{meijaardLinearizedDynamicsEquations2007}, validated experi\-mentally\cite{Kooijman2008} and studied across self-stability, rider control, steady turning, reduced nonholonomic mechanics, IFToMM benchmarks, and kickscooters\cite{Kooijman2011,Sharp2008,Schwab2013,BasuMandal2007,Boyer2018,benchmarkProblemsMultibody2013,IFToMMBicycle,agundezElectricKickscooterMultibody2024}, moves along a relative equilibrium in upright straight rolling\cite{Simo1991,Neimark1972,Zenkov1998,Bloch2015} where sagittal reflection parity ($\mathbb{Z}_2$) decouples the four lateral states. Steady circular turning\cite{BasuMandal2007,Escalona2008} breaks $\mathbb{Z}_2$ parity and weakly couples lateral motion to forward speed, offering a controlled testbed for approximate closure and state augmentation. Moreover, an earlier discrepancy between absolute- and mixed-coordinate frozen spectra of the straight-running bicycle\cite{XiaoThesis2026} motivates separating chart drift from omitted nonholonomic curvature. Second, in hinged and flexible rotorcraft\cite{Coleman1958,Bauchau2001,Bauchau2006,Skjoldan2009}, rotating lead--lag blades couple with compliant supports or wings to trigger mechanical ground resonance\cite{Coleman1958}. Whereas classical Coleman or multi-blade coordinate (MBC) transforms\cite{Skjoldan2009} act on known analytical blade states, general-purpose DAE solvers discretizing closed-loop swashplate linkages and 3D beam blades export solver-selected pivot or mass-orthogonal tangent states whose internal chart and reduced-sensor validity are unknown a priori.

In linear systems theory, a $C^1$ invertible change $\mat{x}_2=\mat{T}(t)\mat{x}_1$ maps $\mat{A}_1$ to $\mat{A}_2=(\dot{\mat{T}}+\mat{T}\mat{A}_1)\mat{T}^{-1}$\cite{Rugh1996}; frozen eigenvalues do not determine LTV stability\cite{Wu1974} outside slowly varying regimes\cite{Desoer1969}, whereas periodic dynamics require Floquet multipliers\cite{Floquet1883}, Lyapunov--Floquet maps\cite{Sinha1996,Skjoldan2009}, or Lyapunov exponents\cite{Masarati2015,cassoniRotorcraftStabilityAnalysis2024}. For LTI reductions $\mat{z}=\mat{C}\mat{x}$, autonomous closure $\Aphys\mat{C}=\mat{C}\mat{A}$ is Aoki's aggregation condition\cite{Aoki1968} ($\ker\mat{C}$ $\mat{A}$-invariant\cite{Wonham1985}, dual to observability reduction\cite{Kalman1963,Silverman1967}), and spectral perturbations follow Bauer--Fike bounds\cite{Bauer1960}. Table~\ref{tab:prior} contrasts the present non-intrusive post-export framework with existing approaches.

\begin{table}[!htbp]
\caption{Positioning relative to representative multibody linearization and state-transformation approaches.\label{tab:prior}}
\centering
\scriptsize\setlength{\tabcolsep}{4pt}
\begin{tabular}{@{}>{\raggedright\arraybackslash}p{0.20\linewidth}>{\raggedright\arraybackslash}p{0.19\linewidth}>{\raggedright\arraybackslash}p{0.28\linewidth}>{\raggedright\arraybackslash}p{0.27\linewidth}@{}}
\toprule
Approach & State choice stage & Moving operating point handling & Reduced closure \& error bounds \\
\midrule
Ortiz and Negrut\cite{Ortiz2006} & pre-linearization & user/rotating coordinates embedded in DAE solver & output sensitivity only; no post-export closure test \\
Escalona and Chamorro\cite{Escalona2008} & pre-linearization & steady circular motion projected to equilibrium & not addressed (full minimal state) \\
Coleman / MBC transforms\cite{Coleman1958,Skjoldan2009} & post-linearization & analytic harmonic $\dot{\mat{T}}+\mat{T}\mat{A}$ on known rotor states & full rotor state ($p=n$); fixed analytical chart \\
Ag\'undez et al.\cite{garcia-agundezLinearizationApproachesGeneral2021,agundezDependentCoordinatesLinearization2024} & coordinate partitioning & prescribed independent sets compared & not addressed \\
Masarati et al.\cite{Masarati2009,masaratiProjectionContinuationMinimal2024,Masarati2026} & solver tangent basis & minimal-coordinate projection continuation & not addressed \\
Aoki\cite{Aoki1968}; Wonham\cite{Wonham1985} & constant LTI systems & not applicable ($\Pdot=\mat{0}$) & exact binary aggregation ($\RP=\mat{0}$) only \\
Xiao and Ren\cite{Xiao2026IJMSD} & solver QR pivoting & eigenvalues interpreted at static equilibria only & not addressed \\
This work & post-linearization (any $\mat{h}(\mat{q},\mat{v},t)$) & fixed-chart $\Pdot$ unifying frozen- and moving-readout exports & scale-invariant $\rho_{P,\infty}$, resolvent/Bauer--Fike bounds, generalized MBC \\
\bottomrule
\end{tabular}
\end{table}

The main contributions of this paper are threefold:
\begin{enumerate}\setlength{\itemsep}{1pt}\setlength{\parskip}{0pt}
\item \emph{Fixed-chart post-linearization realization across readout conventions.} Proposition~\ref{prop:export} shows that frozen-readout exports (INSIDES, MSC Adams, Exudyn\cite{Gerstmayr2024Exudyn}) require the cross-time transition factor $\boldsymbol{\Psi}(t,t_0)=\mat{X}(t_0)\mat{E}(t)$, whereas moving-readout LTV exports (MuJoCo\cite{Todorov2012}) require direct differentiation.
\item \emph{Scale-invariant closure, perturbation bounds, and Lean~4 verification.} Proposition~\ref{prop:scale} proves unconditional diagonal unit-scaling invariance of $\rho_{P,\infty}$ and a Duhamel trajectory bound. Proposition~\ref{prop:approx} establishes complex resolvent error identities, Bauer--Fike modal bounds, three-blade MBC harmonic identities, and $O(k_{\mathrm{bend}}^{-1})$ flexible truncation decay via reactionless inertial projection; 17 core theorems/corollaries and 6 supporting lemmas (23 declarations) are machine-checked in Lean~4\cite{Moura2021Lean}/\texttt{Mathlib4}.
\item \emph{Multi-engine and 118-state closed-loop rotorcraft validation.} Across five multibody implementations, Procedure~\ref{proc:1} reconciles rolling-disk jumps, spinning-rotor instability ($\max|\mu|=2.311$), straight-bicycle frozen drifts (22.2 \inv\ to $\le\sci{3.97}{-8}$ \inv, explaining the $\mathrm{E}(2)=\mathrm{SE}(2)\rtimes\mathbb{Z}_2$ blind spot), steady-turning re-closure ($p=4\to 5$, $\rho_{P,\infty}\le\sci{1.50}{-5}$), Coleman ground resonance, $O(k_{\mathrm{bend}}^{-1})$ blade error decay, and $+1.83$ to $+4.30$ \inv\ ground resonance on a 118-state (265-coordinate, nine-element 3D Timoshenko-beam) four-loop swashplate rotorcraft missed by raw frozen spectra.
\end{enumerate}

The remainder of this paper is organized as follows. Section~\ref{sec:problem} formulates moving-point DAE linearization and state transformations. Section~\ref{sec:method} presents Propositions~\ref{prop:export}--\ref{prop:approx}, the Lean~4 formalization, and Procedure~\ref{proc:1}, with proofs collected in \ref{app:proofs}. Sections~\ref{sec:validation}--\ref{sec:rotorcraft} report the rolling-disk and three-engine rotor benchmarks, the straight and turning bicycle analyses, and the multi-engine and 118-state closed-loop flexible rotorcraft studies. Sections~\ref{sec:discussion} and~\ref{sec:conclusions} discuss limitations and conclude the paper.

\section{Linearization and state transformations at moving operating points}\label{sec:problem}

\subsection{Constrained rigid--flexible equations, recovery maps, and readout maps}\label{sec:exported}

Consider a constrained rigid--flexible multibody system with generalized coordinates $\mat{q}\in\mathbb{R}^{n_q}$ (rigid-body poses, 3D finite-element beam nodal coordinates\cite{Cardona1988,Bauchau2016Validation}, or floating-frame modal coordinates\cite{Zwolfer2023Absolute}), quasi-velocities $\mat{v}\in\mathbb{R}^{n_v}$ obeying $\dot{\mat{q}}=\boldsymbol{\Gamma}(\mat{q})\mat{v}$ ($\boldsymbol{\Gamma}\neq\mat{I}$ for finite rotations paired with angular velocities), and quasi-accelerations $\mat{a}=\dot{\mat{v}}\in\mathbb{R}^{n_v}$. Throughout, $(a,b)$ denotes column tuples and $[\mat{U};\,\mat{V}]$ vertical matrix stacking. The system satisfies $m_h$ holonomic joint, loop, and rheonomic driver constraints $\mat{C}_h(\mat{q},t)=\mat{0}$ ($\mat{J}_h=\partial\mat{C}_h/\partial\mat{q}$) and $m_{nh}$ Pfaffian nonholonomic constraints $\bar{\mat{C}}(\mat{q},\mat{v},t)=\bar{\mat{G}}(\mat{q},t)\mat{v}+\bar{\mat{b}}(\mat{q},t)=\mat{0}$, governed by Lagrange's equations of the first kind with symmetric positive-definite mass matrix $\mat{M}_q(\mat{q})$ and elastic, damping, gyroscopic, and external forces\cite{Xiao2026IJMSD}. For time-independent homogeneous rolling constraints ($\bar{\mat{b}}=\mat{0}$), differentiating $\bar{\mat{C}}=\mat{0}$ gives $\mat{H}(\mat{q},\mat{v},\mat{a})=\bar{\mat{G}}\mat{a}+\dot{\bar{\mat{G}}}\mat{v}=\mat{0}$, with velocity Jacobian
\begin{equation}
\mat{H}_v = \frac{\partial\mat{H}}{\partial\mat{v}} = \dot{\bar{\mat{G}}} + \bar{\mat{C}}_q\,\boldsymbol{\Gamma}(\mat{q}),\qquad \bar{\mat{C}}_q = \frac{\partial(\bar{\mat{G}}\mat{v})}{\partial\mat{q}},\label{eq:Hv}
\end{equation}
which simplifies to $\dot{\bar{\mat{G}}}+\bar{\mat{C}}_q$ only when $\boldsymbol{\Gamma}=\mat{I}$.

Linearizing the index-reduced DAEs along a smooth nominal trajectory $(\mat{q}_0(t),\mat{v}_0(t))$ and eliminating dependent perturbations and multipliers yields an $n$-state LTV system\cite{Xiao2026IJMSD} (assuming no internal first-order aerodynamic or hydraulic states):
\begin{equation}
\dot{\mat{x}}=\mat{A}(t)\,\mat{x}+\mat{B}(t)\,\mat{u},\qquad
\mat{y}=\mat{C}_y(t)\,\mat{x}+\mat{D}_y(t)\,\mat{u},\label{eq:lin}
\end{equation}
where $\mat{x}\in\mathbb{R}^n$ and $\mat{u}\in\mathbb{R}^m$. Writing the ambient perturbation as $\Delta\mat{s}=[\Delta\mat{q};\,\Delta\mat{v}]\in\mathbb{R}^{n_q+n_v}$, the tangent-space recovery map $\mat{E}(t)$ and readout map $\mat{X}(t)$ satisfy
\begin{equation}
\Delta\mat{s}=[\mat{Q}_X(t);\,\mat{V}_X(t)]\mat{x}=\mat{E}(t)\mat{x},\;
\mat{x}=\mat{X}_Q(t)\Delta\mat{q}+\mat{X}_V(t)\Delta\mat{v}=\mat{X}(t)\Delta\mat{s},\;
\mat{X}(t)\mat{E}(t)=\mat{I}_n,\label{eq:recovery}
\end{equation}
where $\mathrm{im}\,\mat{E}(t)$ spans the linearized constraint tangent space. Coordinate-partitioning codes\cite{Wehage1982,kimQRDecompositionState1986,Xiao2026IJMSD} use boolean row selectors $\mat{X}_Q=[\mat{S};\,\mat{0}]$ and $\mat{X}_V=[\mat{0};\,\mat{W}]$ from rank-revealing column pivoting, whereas tangent-orthogonalization modes use a configuration-dependent mass-weighted projection $\mat{R}_M(t)$, so distinct solvers or equivalent models routinely choose different charts $\mat{X}(t)$.

\subsection{Time-varying change of state and non-invariance of frozen spectra}

Under a $C^1$ invertible state transformation $\mat{x}_2=\mat{T}(t)\mat{x}_1$, differentiating along Eq.~\eqref{eq:lin} yields\cite{Rugh1996}
\begin{equation}
\mat{A}_2(t)=\bigl(\dot{\mat{T}}(t)+\mat{T}(t)\mat{A}_1(t)\bigr)\mat{T}^{-1}(t),\;
\mat{B}_2(t)=\mat{T}(t)\mat{B}_1(t),\;
\boldsymbol{\Phi}_2(t,t_0)=\mat{T}(t)\boldsymbol{\Phi}_1(t,t_0)\mat{T}^{-1}(t_0),\label{eq:lyap}
\end{equation}
where $\boldsymbol{\Phi}_i(t,t_0)$ is the state-transition matrix. Finite-horizon input--output responses are preserved unconditionally, whereas infinite-horizon Lyapunov stability equivalence requires $\mat{T}(t)$ and $\mat{T}^{-1}(t)$ to be uniformly bounded\cite{Rugh1996} (e.g., unbounded $x_2=\mathrm{e}^{2t}x_1$ maps $\dot{x}_1=-x_1$ to $\dot{x}_2=+x_2$). Whenever $\dot{\mat{T}}(t_0)\neq\mat{0}$, the frozen matrices $\mat{A}_1(t_0)$ and $\mat{A}_2(t_0)$ are generally non-similar: observing a stationary vector $\dot{\mat{w}}=\mat{0}$ in a frame rotating at rate $\Omega$ via $\mat{x}=\mat{R}_2^{\mathsf{T}}(\Omega t)\mat{w}$, with $\mat{R}_2(\psi)=\exp(\psi\mat{J}_2)$ and $\mat{J}_2=[0,\,-1;\,1,\,0]$, gives $\dot{\mat{x}}=-\Omega\mat{J}_2\mat{x}$ with frozen eigenvalues $\pm\mathrm{i}\Omega$.

In global or nodal finite-element models of rolling vehicles and spinning rotorcraft, wheel or blade orientations evolve continuously (wrapping across $(-\pi,\pi]$ principal-value branch cuts) and closed-loop swashplate linkages sweep through time-varying Jacobian orientations. Whenever the solver chart couples to spinning or orbiting coordinates, $\dot{\mat{T}}\neq\mat{0}$ holds relative to physical stability variables. Consequently, raw frozen-spectrum discrepancies do not by themselves indicate a DAE linearization error, nor can negative frozen real parts certify physical stability without verifying both the state transformation and subspace closure.

\section{Post-linearization physical-state realization}\label{sec:method}

\subsection{Time-dependent physical map and reduced subspace closure}\label{sec:subspace}

Let the analyst specify $p$ smooth physical observables $\mat{h}(\mat{q},\mat{v},t)\in\mathbb{R}^p$ without direct input feedthrough ($\mat{D}_y=\mat{0}$), accommodating fixed-frame vehicle coordinates, co-rotating shaft states, and multi-blade harmonic variables within one formulation. Along the nominal trajectory $(\mat{q}_0(t),\mat{v}_0(t))$, the first-order perturbation is
\begin{equation}
\mat{z}(t)=\mat{h}_q(t)\,\Delta\mat{q}+\mat{h}_v(t)\,\Delta\mat{v}=\mat{P}(t)\,\mat{x}(t),\qquad
\mat{P}(t)=\mat{h}_q(t)\mat{Q}_X(t)+\mat{h}_v(t)\mat{V}_X(t)\in\mathbb{R}^{p\times n},\label{eq:P}
\end{equation}
where $\mat{h}_q=\partial\mat{h}/\partial\mat{q}$ and $\mat{h}_v=\partial\mat{h}/\partial\mat{v}$ are evaluated on the nominal motion and $\Pdot=\mathrm{d}\mat{P}/\mathrm{d}t$ includes explicit time partials. Differentiating $\mat{z}=\mat{P}(t)\mat{x}$ along the LTV dynamics $\dot{\mat{x}}=\mat{A}_{\mathrm{LTV}}(t)\mat{x}+\mat{B}(t)\mat{u}$ gives
\begin{equation}
\dot{\mat{z}}=\mat{F}(t)\,\mat{x}+\Bphys(t)\,\mat{u},\qquad
\mat{F}(t)=\Pdot(t)+\mat{P}(t)\mat{A}_{\mathrm{LTV}}(t),\qquad
\Bphys(t)=\mat{P}(t)\mat{B}(t).\label{eq:zdot}
\end{equation}
For $p=n$ with nonsingular $\mat{P}(t_0)$, Eq.~\eqref{eq:zdot} recovers Eq.~\eqref{eq:lyap} via $\mat{A}_z=\mat{F}\mat{P}^{-1}$.

When $p<n$, $\mat{z}$ obeys closed linear dynamics at $t_0$ if and only if $\mat{F}=\Aphys\mat{P}$ for some $\Aphys\in\mathbb{R}^{p\times p}$. Assuming $\mathrm{rank}(\mat{P})=p$ (rank-deficient sets are rejected), define $\mat{D}_r=\mathrm{diag}(\|\mat{P}_{1,:}\|_2,\dots,\|\mat{P}_{p,:}\|_2)>0$, $\hat{\mat{P}}=\mat{D}_r^{-1}\mat{P}$, and the column-equilibration matrix $\mat{D}_x\in\mathbb{R}^{n\times n}$ from Section~\ref{sec:properties}. With $\bar{\mat{P}}=\hat{\mat{P}}\mat{D}_x=\mat{D}_r^{-1}\mat{P}\mat{D}_x$ and $\bar{\mat{F}}=\mat{D}_r^{-1}\mat{F}\mat{D}_x$, the equilibrated least-squares candidate and realizability residual are
\begin{equation}
\Aphys = \mat{D}_r\bigl(\bar{\mat{F}}\bar{\mat{P}}^{+}\bigr)\mat{D}_r^{-1} = (\mat{F}\mat{D}_x)(\mat{P}\mat{D}_x)^{+},\qquad
\RP = \mat{F}-\Aphys\mat{P},\label{eq:RP}
\end{equation}
where $\bar{\mat{P}}^{+}$ is evaluated via thin singular value decomposition (SVD) to avoid squaring $\mathrm{cond}(\mat{P})$. Exact closure $\RP=\mat{0}$ holds if and only if $\ker\mat{P}\subseteq\ker\mat{F}$ (independent of $\mat{D}_r$ and $\mat{D}_x$), yielding the reduced physical realization
\begin{equation}
\dot{\mat{z}}=\Aphys(t)\,\mat{z}+\Bphys(t)\,\mat{u}.\label{eq:red}
\end{equation}
When $\RP\neq\mat{0}$, $\Aphys$ depends on the right inverse determined by the ambient metric; for constant $\mat{P}$ and $\mat{A}$, $\RP=\mat{0}$ reduces to Aoki's aggregation condition\cite{Aoki1968} ($\ker\mat{P}$ $\mat{A}$-invariant\cite{Wonham1985}). As a minimal non-closed example (\emph{Example~1}), for $\dot{\mat{x}}=[0,\,1;\,-k,\,-c]\mat{x}$ with $\mat{x}=(q,\dot{q})$ and $z=q$ ($p=1,n=2$), $\mat{P}=[1,\,0]$ gives $\mat{F}=[0,\,1]$, $\Aphys=0$, and $\RP=[0,\,1]\neq\mat{0}$ because displacement alone carries no autonomous dynamics.

\subsection{Export-convention compatibility and fixed-chart differentiation}\label{sec:Pdot}

Configuration-dependent readouts $\mat{X}(t)\in\mathbb{R}^{n\times N}$ ($N=n_q+n_v\ge n$) arise whenever solvers employ mass-orthogonal tangent bases, local body-axis frames, switching QR pivots\cite{Gerstmayr2024Exudyn}, or body-frame Lie-algebra tangent spaces\cite{Todorov2012}. Let the constrained tangent dynamics be $\Delta\dot{\mat{s}}=\mat{J}_{\mathrm{tan}}(t)\Delta\mat{s}+\mat{E}(t)\mat{B}(t)\mat{u}$ for $\Delta\mat{s}=\mat{E}(t)\mat{x}$. When $(\mat{X},\mat{E})$ are locally $C^1$, differentiating $\mat{x}(t)=\mat{X}(t)\Delta\mat{s}(t)$ gives $\mat{A}_{\mathrm{LTV}}(t)=\dot{\mat{X}}(t)\mat{E}(t)+\mat{X}(t)\mat{J}_{\mathrm{tan}}(t)\mat{E}(t)$. Solvers follow two export conventions at $t_0$:
\begin{itemize}\setlength{\itemsep}{1pt}\setlength{\parskip}{0pt}
\item \emph{Convention A (frozen-readout export):} the readout $\mat{X}(t_0)$ is held fixed during single-point Jacobian assembly, exporting $\mat{A}_{\mathrm{exp}}(t_0)=\mat{X}(t_0)\mat{J}_{\mathrm{tan}}(t_0)\mat{E}(t_0)=\mat{A}_{\mathrm{LTV}}(t_0)-\dot{\mat{X}}(t_0)\mat{E}(t_0)$.
\item \emph{Convention B (moving-readout LTV export):} the discrete transition map is differentiated across a locally $C^1$ moving frame $\mat{X}(t)$, exporting $\mat{A}_{\mathrm{exp}}(t_0)=\mat{A}_{\mathrm{LTV}}(t_0)$ inclusive of $\dot{\mat{X}}(t_0)\mat{E}(t_0)$.
\end{itemize}

\begin{proposition}[Compatibility of map differentiation with solver export conventions]\label{prop:export}
Suppose the nominal trajectory, ambient physical Jacobian $\mat{H}_{\mathrm{amb}}(t)=[\mat{h}_q(t),\,\mat{h}_v(t)]\in\mathbb{R}^{p\times N}$, and a local tangent frame $\mat{E}_0(t)\in\mathbb{R}^{N\times n}$ spanning $\mathrm{im}\,\mat{E}(t)$ with $\mat{X}(t_0)\mat{E}_0(t_0)=\mat{I}_n$ are continuously differentiable on $[t_0-\delta,t_0+\delta]$ within a single coordinate branch (no principal-value rotation-vector wrap across $\pm\pi$). Allow stencil exports at $t\in[t_0-\delta,t_0+\delta]$ to undergo arbitrary discrete column-pivoting or chart changes $\mat{E}(t)=\mat{E}_0(t)\mat{U}(t)$ ($\mat{U}(t)\in\mathrm{GL}_n(\mathbb{R})$, $\mat{U}(t_0)=\mat{I}_n$), and define the cross-time chart transition matrix
\begin{equation}
\boldsymbol{\Psi}(t,t_0)=\mat{X}(t_0)\,\mat{E}(t)\in\mathbb{R}^{n\times n},\qquad \boldsymbol{\Psi}(t_0,t_0)=\mat{I}_n.\label{eq:Psi}
\end{equation}
By continuity of $\boldsymbol{\Psi}_0(t,t_0)=\mat{X}(t_0)\mat{E}_0(t)$, there exists $\delta'\in(0,\delta]$ with $\sigma_{\min}(\boldsymbol{\Psi}_0(t,t_0))>0$ on $[t_0-\delta',t_0+\delta']$, so $\boldsymbol{\Psi}(t,t_0)=\boldsymbol{\Psi}_0(t,t_0)\mat{U}(t)$ is invertible and $\mat{P}_{\mathrm{fixed}}(t)=\mat{C}_y(t)\boldsymbol{\Psi}^{-1}(t,t_0)$ cancels $\mat{U}(t)$ and remains $C^1$ despite off-center pivot switches. Then:
\begin{enumerate}\setlength{\itemsep}{1pt}\setlength{\parskip}{0pt}
\item Under \emph{Convention A (frozen-readout export)}, the exact operator $\mat{F}(t_0)$ in the fixed chart $\mat{x}_{\mathrm{fixed}}(t)=\mat{X}(t_0)\Delta\mat{s}(t)$ is recovered by
\begin{equation}
\mat{F}(t_0)=\dot{\mat{P}}_{\mathrm{fixed}}(t_0)+\mat{C}_y(t_0)\,\mat{A}_{\mathrm{exp}}(t_0),\qquad
\dot{\mat{P}}_{\mathrm{fixed}}(t_0)=\left.\frac{\mathrm{d}}{\mathrm{d}t}\bigl[\mat{C}_y(t)\,\boldsymbol{\Psi}^{-1}(t,t_0)\bigr]\right|_{t=t_0};\label{eq:convA}
\end{equation}
when $(\mat{X},\mat{E})$ are locally $C^1$ near $t_0$, naive differentiation of $\mat{C}_y(t)$ injects the moving-readout bias $-\mat{C}_y(t_0)\dot{\mat{X}}(t_0)\mat{E}(t_0)$.
\item Under \emph{Convention B (moving-readout LTV export)} with $(\mat{X},\mat{E})$ $C^1$ at $t_0$, direct differentiation $\mat{F}(t_0)=\dot{\mat{C}}_y(t_0)+\mat{C}_y(t_0)\mat{A}_{\mathrm{exp}}(t_0)$ is exact, whereas applying $\boldsymbol{\Psi}^{-1}(t,t_0)$ double-counts $+\mat{C}_y(t_0)\dot{\mat{X}}(t_0)\mat{E}(t_0)$.
\end{enumerate}
When $\mat{X}(t)\equiv\mat{X}(t_0)$ is constant across the stencil, $\dot{\mat{X}}=\mat{0}$ and $\boldsymbol{\Psi}(t,t_0)=\mat{I}_n$, so Conventions A and B coincide.
\end{proposition}

Proposition~\ref{prop:export} is proved in \ref{app:proofs} under $C^1$ smoothness; the fourth-order Richardson stencil in Procedure~\ref{proc:1} additionally assumes $C^5$ smoothness of $\mat{P}_{\mathrm{fixed}}(t)$.

\subsection{Scale-invariant residual, chart independence, and trajectory error bound}\label{sec:properties}

In fixed SI units, the unweighted Frobenius residual $\rho_P^{\mathrm{unw}}:=\allowbreak\fro{\mat{F}-(\mat{F}\mat{P}^+)\mat{P}}/\allowbreak\max(10^{-14},\allowbreak\fro{\mat{F}})$ (abbreviated $\rho_P$ below) suffers from denominator masking when stiff dynamic rows dominate $\fro{\mat{F}}$ across mixed units, while an unfloored denominator vanishes at neutral static modes ($\mat{F}=\mat{0}$). Row-normalizing $\hat{\mat{P}}=\mat{D}_r^{-1}\mat{P}$ first, the active-column equilibration $\mat{D}_x=\mathrm{diag}(d_1,\dots,d_n)$ is defined by
\begin{equation}
d_j=\begin{cases}\|\hat{\mat{P}}_{:,j}\|_2^{-1}, & \|\hat{\mat{P}}_{:,j}\|_2 > 10^{-8}\max_k\|\hat{\mat{P}}_{:,k}\|_2,\\ 1, & \text{otherwise (cyclic/null columns)}.\end{cases}\label{eq:Dx}
\end{equation}
In floating-point arithmetic, the reference implementation supplements the active-column threshold $\epsilon_{\mathrm{col}}=10^{-8}$ in Eq.~\eqref{eq:Dx} with a narrow relative guard band that suppresses spurious branch switches under unit rescaling. Evaluating $\bar{\mat{P}}=\hat{\mat{P}}\mat{D}_x$, $\bar{\mat{F}}=\mat{D}_r^{-1}\mat{F}\mat{D}_x$, and $\bar{\mat{R}}_P=\bar{\mat{F}}-(\bar{\mat{F}}\bar{\mat{P}}^{+})\bar{\mat{P}}=\mat{D}_r^{-1}\RP\mat{D}_x$ defines the row-wise relative realizability residual
\begin{equation}
\rho_{P,\infty}=\max_{1\le i\le p}\frac{\|\mat{e}_i^{\mathsf{T}}\bar{\mat{R}}_P\|_2}{\max\bigl(\tau_{\mathrm{floor},i},\,\|\mat{e}_i^{\mathsf{T}}\bar{\mat{F}}\|_2\bigr)},\quad
\tau_{\mathrm{floor},i}=10^{-14}\|\mat{e}_i^{\mathsf{T}}\bar{\mat{P}}\|_2\max\bigl(1,\fro{\mat{D}_x^{-1}\mat{A}_{\mathrm{exp}}\mat{D}_x}\bigr).\label{eq:rho_row}
\end{equation}

\begin{proposition}[Chart invariance, physical-unit scaling invariance, and trajectory bound]\label{prop:scale}
Assume $\mathrm{rank}(\mat{P}(t))=p$.
\begin{enumerate}\setlength{\itemsep}{1pt}\setlength{\parskip}{0pt}
\item \emph{Exact chart invariance under closure:} Under any invertible time-varying state change $\mat{x}'=\mat{T}(t)\mat{x}$, $\mat{P}'=\mat{P}\mat{T}^{-1}$ and $\mat{F}'=\mat{F}\mat{T}^{-1}$ satisfy $\ker\mat{P}'=\mat{T}\ker\mat{P}$; thus $\RP'=\mat{0}$ if and only if $\RP=\mat{0}$, in which case $\Aphys'=\Aphys$ and $\Bphys'=\Bphys$ are independent of $\mat{T}(t)$, $\mat{D}_r$, $\mat{D}_x$, and the right inverse of $\mat{P}$.
\item \emph{Unconditional invariance under physical unit scaling:} Under any positive diagonal rescaling $\tilde{\mat{z}}=\mat{D}_z\mat{z}$ ($\mat{D}_z=\mathrm{diag}(s_1,\dots,s_p)$, $s_i>0$), $\hat{\mat{P}}$, $\mat{D}_x$, $\bar{\mat{P}}$, $\bar{\mat{F}}$, $\bar{\mat{R}}_P$, and $\tau_{\mathrm{floor},i}$ are unchanged; hence $\tilde{\boldsymbol{A}}_{\mathrm{phys}}=\mat{D}_z\Aphys\mat{D}_z^{-1}$ preserves the characteristic polynomial and $\tilde{\rho}_{P,\infty}=\rho_{P,\infty}$ holds identically.
\item \emph{Finite-horizon projection error bound:} Let $\mat{x}(t)$ solve Eq.~\eqref{eq:lin} and $\hat{\mat{z}}(t)$ solve Eq.~\eqref{eq:red} with $\hat{\mat{z}}(t_0)=\mat{P}(t_0)\mat{x}(t_0)$ and transition matrix $\boldsymbol{\Phi}_{\mathrm{phys}}(t,\tau)$. Then for all $t\ge t_0$,
\begin{equation}
\|\mat{P}(t)\mat{x}(t)-\hat{\mat{z}}(t)\|_2 \le \int_{t_0}^{t}\|\boldsymbol{\Phi}_{\mathrm{phys}}(t,\tau)\|_2\,\|\RP(\tau)\mat{x}(\tau)\|_2\,\mathrm{d}\tau.\label{eq:bound}
\end{equation}
\end{enumerate}
\end{proposition}

The proof is given in \ref{app:proofs}. Passing $\rho_{P,\infty}\le\tau_{\mathrm{tol}}$ certifies \emph{numerical subspace closure} over finite horizons via Eq.~\eqref{eq:bound} and in co-moving frequency/modal domains via Proposition~\ref{prop:approx}; when $p<n$, global asymptotic stability of the full $n$-state system additionally requires that the unobservable complement $\ker\mat{P}$ contain no unstable modes.

\subsection{Approximate closure bounds, generalized Coleman/MBC realization, and formal verification}\label{sec:approx}

Under weak symmetry breaking (e.g., shallow circular turning) or stiff elastic sub-chain truncation, a reduced coordinate vector $\mat{z}$ exhibits small nonzero coupling ($\RP\neq\mat{0}$), while bladed rotorcraft states require post-export transformation into non-rotating multi-blade coordinates. Let $(\tilde{\mat{A}},\tilde{\mat{B}},\tilde{\mat{P}})$ denote time-invariant full-state and readout matrices in a co-moving or full-state Coleman frame ($\dot{\tilde{\mat{x}}}=\tilde{\mat{A}}\tilde{\mat{x}}+\tilde{\mat{B}}\mat{u}$, $\mat{z}=\tilde{\mat{P}}\tilde{\mat{x}}$, $\dot{\tilde{\mat{P}}}=\mat{0}$), and let $(\Aphys,\Bphys)$ be any candidate $p$-state reduced model with $\Bphys=\tilde{\mat{P}}\tilde{\mat{B}}$ and residual $\tilde{\mat{R}}_P=\tilde{\mat{P}}\tilde{\mat{A}}-\Aphys\tilde{\mat{P}}$.

\begin{proposition}[Frequency-domain resolvent error, Bauer--Fike modal bound, and generalized MBC realization]\label{prop:approx}
Let $\tilde{\mat{A}}\in\mathbb{C}^{n\times n}$, $\tilde{\mat{B}}\in\mathbb{C}^{n\times m}$, $\tilde{\mat{P}}\in\mathbb{C}^{p\times n}$, $\Aphys\in\mathbb{C}^{p\times p}$, $\Bphys=\tilde{\mat{P}}\tilde{\mat{B}}$, and $\tilde{\mat{R}}_P=\tilde{\mat{P}}\tilde{\mat{A}}-\Aphys\tilde{\mat{P}}$.
\begin{enumerate}\setlength{\itemsep}{1pt}\setlength{\parskip}{0pt}
\item \emph{Exact resolvent intertwining and transfer-function error bound:} For every $s\notin\sigma(\tilde{\mat{A}})\cup\sigma(\Aphys)$, $(s\mat{I}_p-\Aphys)\tilde{\mat{P}}-\tilde{\mat{P}}(s\mat{I}_n-\tilde{\mat{A}})=\tilde{\mat{R}}_P$, so $\mat{G}_{\mathrm{full}}(s)=\tilde{\mat{P}}(s\mat{I}_n-\tilde{\mat{A}})^{-1}\tilde{\mat{B}}$ and $\mat{G}_{\mathrm{phys}}(s)=(s\mat{I}_p-\Aphys)^{-1}\Bphys$ satisfy
\begin{equation}
\begin{aligned}
\mat{G}_{\mathrm{full}}(s)-\mat{G}_{\mathrm{phys}}(s) &= (s\mat{I}_p-\Aphys)^{-1}\tilde{\mat{R}}_P(s\mat{I}_n-\tilde{\mat{A}})^{-1}\tilde{\mat{B}},\\
\|\mat{G}_{\mathrm{full}}(s)-\mat{G}_{\mathrm{phys}}(s)\|_2 &\le \|(s\mat{I}_p-\Aphys)^{-1}\|_2\,\|\tilde{\mat{R}}_P\|_2\,\|(s\mat{I}_n-\tilde{\mat{A}})^{-1}\tilde{\mat{B}}\|_2,
\end{aligned}\label{eq:resolvent}
\end{equation}
which bounds $\sup_{\omega\in\Omega_{\mathrm{band}}}\|\mat{G}_{\mathrm{full}}(\mathrm{i}\omega)-\mat{G}_{\mathrm{phys}}(\mathrm{i}\omega)\|_2$ at $s=\mathrm{i}\omega$ on any compact band $\Omega_{\mathrm{band}}\subset\mathbb{R}$ disjoint from imaginary-axis poles, even with unstable right-half-plane poles.
\item \emph{Observable modal residual and Bauer--Fike eigenvalue bound:} For any eigenpair $\tilde{\mat{A}}\mat{v}=\lambda\mat{v}$ with $\mat{z}_v=\tilde{\mat{P}}\mat{v}\neq\mat{0}$,
\begin{equation}
(\lambda\mat{I}_p-\Aphys)\mat{z}_v = +\tilde{\mat{R}}_P\mat{v},\qquad
\sigma_{\min}(\lambda\mat{I}_p-\Aphys)\le \frac{\|\tilde{\mat{R}}_P\mat{v}\|_2}{\|\tilde{\mat{P}}\mat{v}\|_2}.\label{eq:modal_res}
\end{equation}
If $\Aphys=\allowbreak\mat{V}_{\mathrm{phys}}\mathrm{diag}(\mu_1,\dots,\mu_p)\mat{V}_{\mathrm{phys}}^{-1}$ is diagonalizable with eigenvector condition number $\kappa_2(\mat{V}_{\mathrm{phys}})=\allowbreak\|\mat{V}_{\mathrm{phys}}\|_2\allowbreak\|\mat{V}_{\mathrm{phys}}^{-1}\|_2$, at least one reduced eigenvalue $\mu_k$ obeys
\begin{equation}
\min_{1\le k\le p}|\lambda-\mu_k|\le \kappa_2(\mat{V}_{\mathrm{phys}})\,\frac{\|\tilde{\mat{R}}_P\mat{v}\|_2}{\|\tilde{\mat{P}}\mat{v}\|_2}.\label{eq:bf}
\end{equation}
\item \emph{Three-blade generalized Coleman/MBC realization identities:} For blade azimuths $\psi_k(t)=\Omega t+2\pi(k-1)/3$ ($k=1,2,3$), define
\begin{equation}
\mat{T}_{\mathrm{MBC}}(\psi)=\begin{bmatrix}
\tfrac{1}{3} & \tfrac{1}{3} & \tfrac{1}{3}\\[2pt]
\tfrac{2}{3}\cos\psi_1 & \tfrac{2}{3}\cos\psi_2 & \tfrac{2}{3}\cos\psi_3\\[2pt]
\tfrac{2}{3}\sin\psi_1 & \tfrac{2}{3}\sin\psi_2 & \tfrac{2}{3}\sin\psi_3
\end{bmatrix},\qquad
\mat{T}_{\mathrm{MBC}}^{-1}(\psi)=\begin{bmatrix}
1 & \cos\psi_1 & \sin\psi_1\\
1 & \cos\psi_2 & \sin\psi_2\\
1 & \cos\psi_3 & \sin\psi_3
\end{bmatrix}.\label{eq:mbc}
\end{equation}
Then for all $\psi,\Omega,t,a,b\in\mathbb{R}$: (i) $\mat{T}_{\mathrm{MBC}}(\psi)\mat{T}_{\mathrm{MBC}}^{-1}(\psi)=\mat{T}_{\mathrm{MBC}}^{-1}(\psi)\mat{T}_{\mathrm{MBC}}(\psi)=\mat{I}_3$; (ii) $\dot{\mat{T}}_{\mathrm{MBC}}(\Omega t)\mat{T}_{\mathrm{MBC}}^{-1}(\Omega t)=\mathrm{blkdiag}(0,+\Omega\mat{J}_2)$ is time-invariant and skew-symmetric; and (iii) every $C_3$-circulant matrix $\mat{M}_{\mathrm{circ}}(a,b)=(a-b)\mat{I}_3+b\mat{1}_{3\times 3}$ satisfies $\mat{T}_{\mathrm{MBC}}(\psi)\mat{M}_{\mathrm{circ}}(a,b)\mat{T}_{\mathrm{MBC}}^{-1}(\psi)=\mathrm{diag}(a+2b,a-b,a-b)$.
\end{enumerate}
\end{proposition}

Proposition~\ref{prop:approx} is proved in \ref{app:proofs}.

\textit{Post-export generalized MBC assembly and reactionless flexible sub-chains.} Using Proposition~\ref{prop:approx}(3), let a black-box DAE solver export fixed-frame output Jacobians $(\mat{C}_{q,\mathrm{fix}},\mat{C}_{v,\mathrm{fix}})$ together with $n_b$ local rotating-frame coordinates $\mat{q}_{\mathrm{rot},k}=\mat{C}_{q,\mathrm{bl},k}(t)\mat{x}$ and co-rotating material rates $\dot{\mat{q}}_{\mathrm{rot},k}=\mat{C}_{v,\mathrm{bl},k}(t)\mat{x}$ (after subtracting hub carrier spin $\Omega\mat{e}_z\times(\cdot)$) on blades $k=1,2,3$. Stacking $\mat{Q}_j=[\mat{C}_{q,\mathrm{bl},1,j};\,\mat{C}_{q,\mathrm{bl},2,j};\,\mat{C}_{q,\mathrm{bl},3,j}]$ and $\mat{V}_j=[\mat{C}_{v,\mathrm{bl},1,j};\,\mat{C}_{v,\mathrm{bl},2,j};\,\mat{C}_{v,\mathrm{bl},3,j}]$ for each $j\in\{1,\dots,n_b\}$ forms the non-rotating MBC rows
\begin{equation}
\mat{P}_{q,\mathrm{MBC},j}(t)=\mat{T}_{\mathrm{MBC}}(\Omega t)\,\mat{Q}_j(t),\qquad
\mat{P}_{v,\mathrm{MBC},j}(t)=\dot{\mat{T}}_{\mathrm{MBC}}(\Omega t)\,\mat{Q}_j(t)+\mat{T}_{\mathrm{MBC}}(\Omega t)\,\mat{V}_j(t),\label{eq:P_mbc}
\end{equation}
yielding $\mat{P}_{\mathrm{MBC}}(t)=[\mat{C}_{q,\mathrm{fix}};\,\mat{P}_{q,\mathrm{MBC}};\,\mat{C}_{v,\mathrm{fix}};\,\mat{P}_{v,\mathrm{MBC}}]\in\mathbb{R}^{p\times n}$. Next, when truncating internal elastic coordinates $\mat{q}_2$ of stiffness $k_{\mathrm{bend}}$ while retaining macro-coordinates $\mat{q}_1$ under mass partition $\mat{M}=[\mat{M}_{11},\mat{M}_{12};\,\mat{M}_{21},\mat{M}_{22}]$, naive point sensors $(\mat{q}_1,\dot{\mat{q}}_1)$ retain $O(1)$ elastic reaction forces $(\mat{M}^{-1})_{12}k_{\mathrm{bend}}\mat{q}_2$ as $k_{\mathrm{bend}}\to\infty$. Whenever $\dot{\mat{M}}_{11}=\mat{0}$, $\dot{\mat{M}}_{12}=\mat{0}$, and internal forces $[\mat{0};\,-k_{\mathrm{bend}}\mat{q}_2-c_{\mathrm{bend}}\dot{\mat{q}}_2]$ ($c_{\mathrm{bend}}=\beta k_{\mathrm{bend}}$) do no virtual work on $\mat{q}_1$, the \emph{reactionless inertial-projection coordinates}
\begin{equation}
\bar{\mat{q}}_1=\mat{q}_1+\mat{M}_{11}^{-1}\mat{M}_{12}\,\mat{q}_2\label{eq:inertial_proj}
\end{equation}
cancel $k_{\mathrm{bend}}$ and $c_{\mathrm{bend}}$ identically from $\ddot{\bar{\mat{q}}}_1=-\mat{M}_{11}^{-1}(\mat{C}_{11}\dot{\mat{q}}_1+\mat{C}_{12}\dot{\mat{q}}_2+\mat{K}_{11}\mat{q}_1+\mat{K}_{12}\mat{q}_2-\mat{u}_1)$. In compliance-scaled states $\tilde{\mat{x}}=(\mat{q}_1,\check{\mat{q}}_2,\dot{\mat{q}}_1,\dot{\check{\mat{q}}}_2)$ with $(\check{\mat{q}}_2,\dot{\check{\mat{q}}}_2)=(k_{\mathrm{bend}}/k_{\mathrm{ref}})(\mat{q}_2,\dot{\mat{q}}_2)$ and $\Aphys=(\tilde{\mat{P}}\tilde{\mat{A}})\tilde{\mat{P}}^{+}$, uniform boundedness of $\mat{M}_{11}^{-1},\mat{M}_{12},\mat{K}_{1j},\mat{C}_{1j}$ implies $\tilde{\mat{P}}=[\mat{I},\,\mat{0},\,\mat{0},\,\mat{0};\,\mat{0},\,\mat{0},\,\mat{I},\,\mat{0}]+O(k_{\mathrm{bend}}^{-1})$ and $\|\tilde{\mat{R}}_P\|_2=O(k_{\mathrm{bend}}^{-1})$. Equations~\eqref{eq:resolvent} and~\eqref{eq:bf} then guarantee $O(k_{\mathrm{bend}}^{-1})$ modal and compact-band frequency-response error decay whenever $\|\tilde{\mat{P}}\mat{v}\|_2/\|\mat{v}\|_2\ge c_0>0$, $\kappa_2(\mat{V}_{\mathrm{phys}})$, and both resolvents remain uniformly bounded (Section~\ref{sec:flex_trunc}). Conversely, in raw uncondensed radian coordinates, $\mat{D}_x$ in Eq.~\eqref{eq:Dx} normalizes active columns to unit norm, undoing $(k_{\mathrm{ref}}/k_{\mathrm{bend}})$ to yield a stiffness-independent $\rho_{P,\infty}$ that flags omitted continuum axial, bending, torsional, or linkage states (Section~\ref{sec:flex118}).

\textit{Machine-checked formal verification in Lean~4.} To exclude sign, dimension, or hypothesis omissions in the matrix calculus and perturbation bounds, the core algebraic and operator-calculus results of Propositions~\ref{prop:export}--\ref{prop:approx} are machine-checked in Lean~4.36.0\cite{Moura2021Lean} with \texttt{Mathlib4} v4.36.0. The formalization (\texttt{PostLinearizationRealization.lean}) contains 17 core theorems/corollaries and 6 supporting lemmas (23 verified declarations) with zero \texttt{sorry} tokens, depending solely on Lean's standard logical axioms (\texttt{propext}, \texttt{Classical.choice}, and \texttt{Quot.sound}). It verifies rectangular ($N\neq n$) Convention-A/B fixed-chart differentiation and off-center pivot-switch smoothness, unconditional unit-scaling invariance of $\rho_{P,\infty}$ and Duhamel bounds, complex resolvent and Bauer--Fike bounds, three-blade MBC inversion with its $+\Omega\mat{J}_2$ generator and circulant diagonalization, stiffness/damping cancellation in Eq.~\eqref{eq:inertial_proj}, and $\mathrm{E}(2)=\mathrm{SE}(2)\rtimes\mathbb{Z}_2$ semidirect conjugation alongside half-period rotor similarity $\mat{T}_{\mathrm{f2r}}(\pi/\Omega)=-\mat{T}_{\mathrm{f2r}}(0)$. Matrix-exponential spectral mapping and asymptotic resolvent boundedness are stated analytically, while International System of Quantities dimensional consistency is audited via seven companion formula certificates in the reproducibility archive.

\subsection{Executable realization procedure}\label{sec:procedure}

Procedure~\ref{proc:1} summarizes the executable algorithm, where multi-instant variation across $\{t_1,\dots,t_M\}$ is measured by
\begin{equation}
\delta_{t_0}(\Aphys)=\frac{\max_{1\le a<b\le M}\fro{\Aphys(t_a)-\Aphys(t_b)}}{\frac{1}{M}\sum_{a=1}^{M}\max\bigl(1,\,\fro{\Aphys(t_a)}\bigr)}.\label{eq:t0var}
\end{equation}
Because completing a closed state $\mat{z}$ to $(\mat{z},\mat{w})$ yields a block-triangular system, stability of $\mat{z}$ makes no claim about hidden cyclic states $\mat{w}$.

\begin{procedure}[Post-linearization physical-state realization]\label{proc:1}
\begin{enumerate}\setlength{\itemsep}{1pt}\setlength{\parskip}{0pt}
\item \emph{Stencil export.} Export $\mat{A}_{\mathrm{exp}}(t_0)$, $\mat{B}(t_0)$, and $(\mat{C}_y,\mat{E},\mat{X})$ at $t_0$, $t_0\pm\Delta t$, and $t_0\pm\Delta t/2$ (plus $t_0\pm\Delta t/4$ for step-halving checks) within one continuous orientation branch.
\item \emph{Chart and rank gate.} Set $\mat{P}_{\mathrm{use}}(t)=\mat{P}(t)\boldsymbol{\Psi}^{-1}(t,t_0)$ under Convention~A (requiring $\sigma_{\min}(\boldsymbol{\Psi})>\tau_{\mathrm{chart}}=10^{-6}$) and $\mat{P}_{\mathrm{use}}(t)=\mat{P}(t)$ under Convention~B. Require $\|\mat{P}_{\mathrm{use},i,:}(t_0)\|_2>0$ and thin-SVD rank $\sigma_p(\bar{\mat{P}})>10^{-10}\sigma_1(\bar{\mat{P}})$ on $\bar{\mat{P}}=\mat{D}_r^{-1}\mat{P}_{\mathrm{use}}(t_0)\mat{D}_x$.
\item \emph{Derivative and convergence gate.} Form $\Pdot^{(4)}_{\Delta t}=(4\mat{D}_{\Delta t/2}-\mat{D}_{\Delta t})/3$ from $\mat{D}_h=[\mat{P}_{\mathrm{use}}(t_0+h)-\mat{P}_{\mathrm{use}}(t_0-h)]/(2h)$. With six-point exports, set $\mat{F}=\Pdot^{(4)}_{\Delta t/2}+\mat{P}_{\mathrm{use}}(t_0)\mat{A}_{\mathrm{exp}}(t_0)$, $\bar{\mat{F}}=\mat{D}_r^{-1}\mat{F}\mat{D}_x$, and require $\hat{\varepsilon}_F=\max_{1\le i\le p}\|\mat{e}_i^{\mathsf{T}}\mat{D}_r^{-1}(\Pdot^{(4)}_{\Delta t}-\Pdot^{(4)}_{\Delta t/2})\mat{D}_x\|_2/\max(\tau_{\mathrm{floor},i},\|\mat{e}_i^{\mathsf{T}}\bar{\mat{F}}\|_2)\le\tau_{\mathrm{fd,max}}$ ($10^{-5}$); four-point exports use $\Pdot^{(4)}_{\Delta t}$ ($\hat{\varepsilon}_F=\text{null}$).
\item \emph{Candidate realization.} Set $\Bphys=\mat{P}_{\mathrm{use}}(t_0)\mat{B}(t_0)$; set $\Aphys=\mat{F}\mat{P}_{\mathrm{use}}^{-1}(t_0)$ ($\rho_{P,\infty}=0$) if $p=n$, or evaluate Eqs.~\eqref{eq:RP} and~\eqref{eq:rho_row} if $p<n$.
\item \emph{Closure gate.} Certify numerical closure if $\rho_{P,\infty}\le\max(10\,\hat{\varepsilon}_F,\,\tau_{\mathrm{tol}})$ ($\tau_{\mathrm{tol}}=5\times 10^{-5}$, cap $10^{-4}$); otherwise augment $\mat{z}$ or report $(\Aphys,\Bphys)$ as an approximate model bounded by Eq.~\eqref{eq:bound} and Proposition~\ref{prop:approx}(1)--(2).
\item \emph{Time-invariance screen.} Repeat Steps~1--5 at $M\ge 4$ non-aliased instants (in $(0,T/2)$ if periodic). Use eigenvalues of $\Aphys$ if $\delta_{t_0}(\Aphys)\le\max(10\,\hat{\varepsilon}_F,\,\tau_{\mathrm{tol}})$ without structural periodic asymmetry; else compute Floquet multipliers\cite{Floquet1883} or integrate Eq.~\eqref{eq:red} (checking $\ker\mat{P}$ stability when $p<n$).
\item \emph{Dynamical check.} Verify at least one trajectory or transfer function against an independent model or nonlinear DAE perturbation.
\end{enumerate}
\end{procedure}

\section{Foundational closed-form and multi-engine rigid benchmarks}\label{sec:validation}

This section tests Propositions~\ref{prop:export} and~\ref{prop:scale} and Procedure~\ref{proc:1} on two closed-form rigid mechanisms isolating nonholonomic rolling and holonomic continuous spin, including state-matrix exports from MSC Adams 2020 and MuJoCo 4.2.0.

\subsection{Free rolling disk: nonholonomic relative equilibrium and non-closed output trend}\label{sec:disk}

Isolating the bicycle rear wheel yields a free rolling disk of mass $m=2$ kg, radius $r=0.3$ m, moments of inertia $I_d=0.0603$ and $I_p=0.12$ kg\,m$^2$, and $g=9.81$ m/s$^2$ ($n=8$ global states). Along straight rolling at speed $v$ ($\Omega=v/r\ge 0$), symbolic derivation in SymPy\cite{Meurer2017} reproduces the linearized equations in $z$-up coordinates ($x$ forward, $y$ left, $z$ up)\cite{Neimark1972,OReilly1996},
\begin{equation}
(I_d+mr^2)\,\ddot\phi-(I_p+mr^2)\,\Omega\,\dot\psi-mgr\,\phi=0,\qquad
I_d\,\ddot\psi+I_p\,\Omega\,\dot\phi=0,\label{eq:disk}
\end{equation}
while converting to the solver's SAE $z$-down frame ($\psi_{\mathrm{SAE}}=-\psi$) flips both gyroscopic signs and preserves all eigenvalues and residual norms. For $\mat{z}=(\phi, \dot\phi, \dot\psi)$ ($p=3$),
\begin{equation}
\Aphys^{\mathrm{disk}}=\begin{bmatrix}0&1&0\\ \tfrac{mgr}{I_d+mr^2}&0&\tfrac{(I_p+mr^2)\Omega}{I_d+mr^2}\\ 0&-\tfrac{I_p\Omega}{I_d}&0\end{bmatrix},\quad
\lambda_{1}=0,\quad \lambda_{2,3}^2=\frac{mgr}{I_d+mr^2}-\frac{I_p(I_p+mr^2)\Omega^2}{I_d(I_d+mr^2)},\label{eq:diskA}
\end{equation}
which becomes neutrally stable above $v_{\mathrm{crit}}=0.9420$ m/s. Because world angular rates mix axle spin $-\Omega$ with yaw and lean ($\omega_x=\dot\phi+\Omega\psi_{\mathrm{SAE}}$, $\omega_z=\dot\psi_{\mathrm{SAE}}-\Omega\phi$), spin-free observables are formed from the unit axle vector $\mat{a}=\mat{R}\mat{e}_y$ and $\dot{\mat{a}}=\boldsymbol{\omega}\times\mat{a}$ as $\phi=\arcsin(a_z)$, $\dot\phi=\dot{a}_z/\sqrt{1-a_z^2}$, and $\dot\psi=-\dot\psi_{\mathrm{SAE}}=(a_y\dot{a}_x-a_x\dot{a}_y)/(a_x^2+a_y^2)$ ($\fro{\mat{C}_y-\mat{P}}\le\sci{1.10}{-11}$). Throughout the numerical sections, $e_\lambda$ (\inv) denotes the maximum Hungarian-matched eigenvalue error and $e_A=\fro{\Aphys-\Aref}/\max(1,\fro{\Aref})$ the relative matrix error.

\begin{figure}[!htb]
\centering
\includegraphics[width=0.84\linewidth]{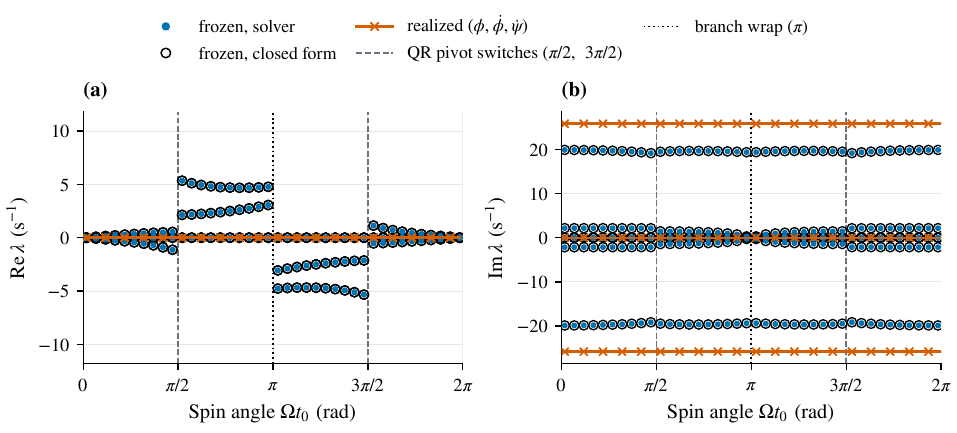}
\caption{Frozen versus realized spectra of the free rolling disk (INSIDES, \texttt{PIVOT}) at $v=5$ m/s across spin angle $\Omega t_0\in[0.05,2\pi-0.05]$ rad: (a) real and (b) imaginary parts. Dots and circles denote solver and mapped closed-form eight-state frozen eigenvalues, while horizontal lines and crosses denote the three realized eigenvalues of $(\phi,\dot\phi,\dot\psi)$. Dashed lines at $\pi/2,3\pi/2$ mark QR pivot switches and the dotted line at $\pi$ marks the $(-\pi,\pi]$ rotation-vector branch wrap.\label{fig:disk}}
\end{figure}

Running production INSIDES (\texttt{COORDINATES = PIVOT}) across $v=0:0.5:10$ m/s and $t_0\in\{0.01,0.1,0.5\}$ s (63 cases, spin angles exceeding $5\pi$) plus a 40-point sweep over $\Omega t_0\in[0.05,2\pi-0.05]$ rad at $v=5$ m/s (Fig.~\ref{fig:disk}), Procedure~\ref{proc:1} recovers $\mat{z}=(\phi, \dot\phi, \dot\psi)$ with $e_A\le\sci{3.55}{-10}$, $e_\lambda\le\sci{2.44}{-9}$ \inv, and $\rho_{P,\infty}\le\sci{6.94}{-9}$ ($\rho_P\le\sci{5.20}{-9}$) over all 63 cases. Raw frozen eigenvalues deviate from Eq.~\eqref{eq:diskA} by up to 15.9 \inv, reversing sign at the $\Omega t_0=\pi$ rotation-vector branch cut and splitting into $\pm 5$ \inv\ real pairs at the $\pi/2$ and $3\pi/2$ QR pivot switches (Fig.~\ref{fig:disk}a); mapping the 8-state analytical model via the $\mathrm{SO}(3)$ left Jacobian\cite{Cardona1988} and Eq.~\eqref{eq:lyap} matches every frozen branch within $\sci{1.10}{-3}$ \inv\ ($\epsilon_{\mathrm{mach}}^{1/3}$ splitting of the third-order zero Jordan block, seven-digit match on nonzero roots), proving that the discontinuities are pure chart artifacts. Conversely, for the non-closed subset $\mat{z}'=(\phi,\dot\phi)$ ($p=2$, where yaw-rate perturbations in $\ker\mat{P}'$ induce lean acceleration $b=(I_p+mr^2)\Omega/(I_d+mr^2)=4.161\,v$ \inv\ for $v>0$), the equilibrated residual remains $O(1)$ at $\rho_{P,\infty}(\mat{z}')\in[0.314,0.933]$ (canonical orthogonal residual $\rho_{P,\infty}^{\mathrm{can}}\in[0.167,0.862]$), whereas quadratic growth of $\fro{\Pdot}$ from $14.1$ ($v=1$ m/s) to $859.3$ ($v=10$ m/s) causes the unweighted ratio $\rho_P^{\mathrm{unw}}(\mat{z}')$ to peak at $0.759$ ($v=2$ m/s) and artificially drop to $0.167$ at $v=10$ m/s.

\subsection{Spinning rigid rotor across three multibody engines: export conventions and parametric instability}\label{sec:rotor}

To verify Proposition~\ref{prop:export} across commercial and open-source codes, a rigid rotor ($m=1$ kg, zero gravity) is pinned at $(0,0,0)$ by a spherical joint ($n=6$) and restrained at its shaft tip $(0,0,1)$ m by two orthogonal zero-preload springs ($K=100$ N/m, natural length $1$ m) anchored at $(1,0,1)$ and $(0,1,1)$ m, producing isotropic tilt stiffness $k_t=100$ N\,m/rad, constant spin $\Omega$ about $+z$, and reference frequency $\omega_0=\sqrt{k_t/I_d}=31.6228$ rad/s ($I_d=0.1$ kg\,m$^2$). From the shaft vector $\mat{u}=\mat{R}\mat{e}_z$ and $\dot{\mat{u}}=\boldsymbol{\omega}\times\mat{u}$, fixed-frame tilts $\mat{z}_{\mathrm{fix}}=(\theta_x, \theta_y, \dot\theta_x, \dot\theta_y)$ use $\theta_x=-\mathrm{atan2}(u_y, u_z)$ and $\theta_y=\mathrm{atan2}(u_x, u_z)$, whereas rotating-frame tilts $\mat{z}_{\mathrm{rot}}=\mat{T}_{\mathrm{f2r}}(t)\mat{z}_{\mathrm{fix}}$ satisfy
\begin{equation}
\mat{T}_{\mathrm{f2r}}(t)=\begin{bmatrix}\mat{R}_2^{\mathsf{T}}(\Omega t)&\mat{0}\\ -\Omega\mat{J}_2\mat{R}_2^{\mathsf{T}}(\Omega t)&\mat{R}_2^{\mathsf{T}}(\Omega t)\end{bmatrix},\qquad
\Aphys^{\mathrm{rot}}=\begin{bmatrix}\mat{0}&\mat{I}_2\\ -\mat{M}_r^{-1}\mat{K}_r&-\mat{M}_r^{-1}\mat{G}_r\end{bmatrix},\label{eq:rotorA}
\end{equation}
with $\mat{M}_r=\mathrm{diag}(I_{xx},I_{yy})$, $\mat{K}_r=\mathrm{diag}(k_t+(I_{zz}-I_{yy})\Omega^2,\,k_t+(I_{zz}-I_{xx})\Omega^2)$, and $\mat{G}_r=(I_{xx}+I_{yy}-I_{zz})\Omega\mat{J}_2$. Although $\Aphys^{\mathrm{fix}}(t)$ has period $\pi/\Omega$ when $I_{xx}\neq I_{yy}$, $\mat{T}_{\mathrm{f2r}}(\pi/\Omega)=-\mat{T}_{\mathrm{f2r}}(0)$ and $\mat{T}_{\mathrm{f2r}}(2\pi/\Omega)=\mat{T}_{\mathrm{f2r}}(0)$ (machine-checked in Lean~4), so the full-revolution monodromy matrix $\boldsymbol{\Phi}_{\mathrm{fix}}(2\pi/\Omega,0)$ has eigenvalues $\exp(2\pi\lambda(\Aphys^{\mathrm{rot}})/\Omega)$ without sign flip.

\begin{figure}[!htb]
\centering
\includegraphics[width=0.84\linewidth]{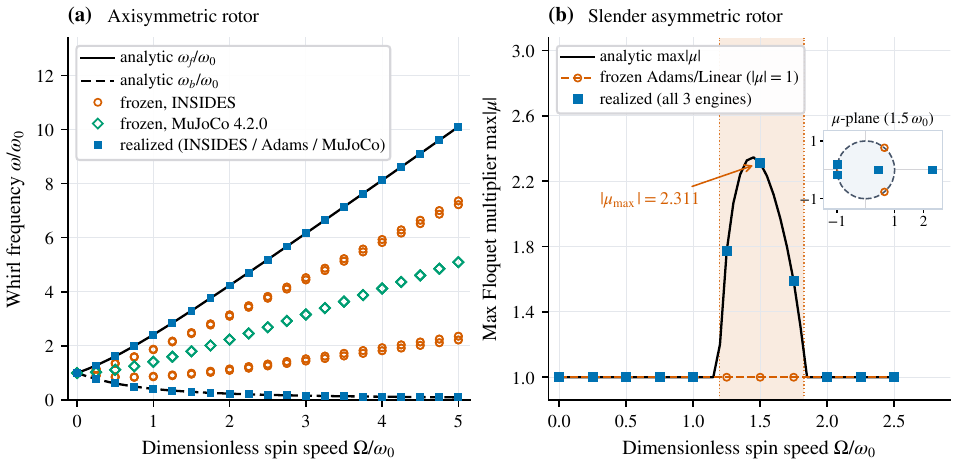}
\caption{Spinning rigid rotor across INSIDES, MSC Adams 2020, and MuJoCo 4.2.0: (a) Campbell diagram of the axisymmetric rotor ($I_{xx}=I_{yy}=0.1,I_{zz}=0.2$ kg\,m$^2$) comparing analytic whirl curves with raw frozen and realized frequencies; (b) maximum Floquet multiplier of the slender asymmetric rotor ($I_{xx}=0.08,I_{yy}=0.12,I_{zz}=0.05$ kg\,m$^2$) across its parametric instability band $\Omega/\omega_0\in(1.20,1.83)$ (shaded). Single-time frozen \texttt{Adams/Linear} eigenvalues predict $|\mu|=1$, whereas Procedure~\ref{proc:1} recovers $\max|\mu|=2.311$ in all three engines.\label{fig:rotor}}
\end{figure}

Three engines were tested (Table~\ref{tab:rotor}, Fig.~\ref{fig:rotor}): (1) \emph{INSIDES} (\texttt{PIVOT}, global rotation vectors); (2) \emph{MSC Adams 2020} (Build 2020.0.0-CL711253, \texttt{LINEAR/STATEMAT}, exporting frozen local body-axis states \texttt{AX/AY/AZ(BCS)} under \emph{Convention~A}); and (3) \emph{MuJoCo 4.2.0}\cite{Todorov2012} (\texttt{mjd\_transitionFD} with two-step Euler Richardson extrapolation at $\Delta t_{\mathrm{sim}}\in\{2,1\}\times 10^{-6}$ s, body-frame quaternion tangent states under \emph{Convention~B}):
\begin{itemize}\setlength{\itemsep}{1pt}\setlength{\parskip}{0pt}
\item \emph{Axisymmetric} ($I_{xx}=I_{yy}=0.1$, $I_{zz}=0.2$ kg\,m$^2$, $\Omega/\omega_0\in[0,5]$): analytic fixed-frame whirl frequencies $\omega_{f,b}=[(I_{zz}^2\Omega^2+4I_dk_t)^{1/2}\pm I_{zz}\Omega]/(2I_d)$\cite{Friswell2010} are missed by raw INSIDES frozen roots (up to $85.4$ rad/s drift) and MuJoCo body-frame branches $|\omega_{f,b}\mp\Omega|$ (up to $158.1$ rad/s; Fig.~\ref{fig:rotor}a). Procedure~\ref{proc:1} recovers $\omega_{f,b}$ within $\sci{6.69}{-10}$ rad/s (INSIDES), $\sci{2.05}{-12}$ rad/s (Adams), and $\sci{1.41}{-6}$ rad/s (MuJoCo) with $\rho_{P,\infty}\le\sci{1.96}{-14}$, whereas swapping Conventions~A and~B inflates Adams and MuJoCo errors to $158.1$ rad/s.
\item \emph{Thin-disk asymmetric} ($I_{xx}=0.08$, $I_{yy}=0.12$, $I_{zz}=0.20$ kg\,m$^2$, $\Omega/\omega_0\in[0,5]$): $\mat{G}_r=\mat{0}$ and $\mat{K}_r>0$ give $|\mu|=1$. Fixed-frame realization is closed ($\rho_{P,\infty}\le\sci{2.5}{-14}$) but periodic ($\delta_{t_0}\in[0.372,0.388]$), routing Step~6 to 48-sample spline Floquet integration (error $\le\sci{8.34}{-6}$), while rotating-frame realization restores LTI constancy ($\delta_{t_0}\le\sci{2.78}{-12}$).
\item \emph{Slender unstable asymmetric} ($I_{xx}=0.08$, $I_{yy}=0.12$, $I_{zz}=0.05$ kg\,m$^2$, $\Omega/\omega_0\in[0,2.5]$): centrifugal softening induces parametric instability over $\Omega/\omega_0\in(1.195,\allowbreak 1.826)$, reaching $+6.325210$ \inv\ ($|\mu_{\max}|=2.311380$) at $\Omega/\omega_0=1.5$ ($\Omega=47.43$ rad/s). Single-time frozen \texttt{Adams/Linear} eigenvalues are purely imaginary ($\pm 40.8758\mathrm{i}$ and $\pm 24.9689\mathrm{i}$ \inv, $\max\mathrm{Re}\,\lambda=\sci{9.52}{-14}$ \inv; Fig.~\ref{fig:rotor}b). Procedure~\ref{proc:1} flags $\delta_{t_0}\in[0.392,0.394]$ in the fixed frame to recover $|\mu_{\max}|=2.311380$ within $\sci{1.66}{-5}$ to $\sci{1.68}{-5}$ across all three engines, and extracts $+6.325210$ \inv\ in the rotating frame within $\sci{1.22}{-10}$ \inv\ (INSIDES), $\sci{4.59}{-12}$ \inv\ (Adams), and $\sci{2.67}{-7}$ \inv\ (MuJoCo).
\end{itemize}

\begin{table}[!htb]
\caption{Spinning rigid rotor ($m=1$ kg, $k_t=100$ N\,m/rad, $\omega_0=31.6228$ rad/s) validated across INSIDES, MSC Adams 2020 (Convention~A), and MuJoCo 4.2.0 (Convention~B) for three inertia configurations.\label{tab:rotor}}
\centering
\scriptsize\setlength{\tabcolsep}{1.8pt}
\begin{tabular*}{\linewidth}{@{\extracolsep{\fill}}llccccc@{}}
\toprule
Config.\ ($\Omega/\omega_0$) & Engine (conv.) & Frz.\ err. & Rz.\ err. & Max $\rho_{P,\infty}$ & $\delta_{t_0}(\Aphys)$ & Floquet err.$^{b}$ \\
\midrule
Axisym.\ $[0,5]$ & INSIDES & 85.4 rad/s & \sci{6.69}{-10} rad/s & \sci{1.8}{-14} & \sci{1.02}{-10} & -- \\
Axisym.\ $[0,5]$ & Adams (A)$^{a}$ & \sci{2.05}{-12} rad/s & \sci{2.05}{-12} rad/s & \sci{1.96}{-14} & $<\sci{1}{-13}$ & -- \\
Axisym.\ $[0,5]$ & MuJoCo (B)$^{a}$ & 158.1 rad/s & \sci{1.41}{-6} rad/s & \sci{4.60}{-15} & $<\sci{1}{-9}$ & -- \\
\midrule
Thin-disk, fix.\ $[0,5]$ & INSIDES & -- & periodic LTV & \sci{2.5}{-14} & $0.372$--$0.388$ & \sci{8.34}{-6} \\
Thin-disk, rot.\ $[0,5]$ & INSIDES & -- & \sci{4.77}{-10} rad/s & \sci{3.1}{-14} & \sci{2.78}{-12} & \sci{3.02}{-11} \\
\midrule
Slender, fix.\ ($1.5$) & all 3 engines & missed$^{c}$ & periodic LTV & $\le\sci{2.0}{-14}$ & $0.392$--$0.394$ & $\le\sci{1.68}{-5}$ \\
Slender, rot.\ $[0,2.5]$ & INSIDES & -- & \sci{1.22}{-10} \inv & \sci{2.2}{-14} & $<\sci{3}{-12}$ & $<\sci{1}{-10}$ \\
Slender, rot.\ $[0,2.5]$ & Adams (A) & 6.33 \inv$^{c}$ & \sci{4.59}{-12} \inv & \sci{1.9}{-14} & $<\sci{1}{-13}$ & $<\sci{1}{-12}$ \\
Slender, rot.\ $[0,2.5]$ & MuJoCo (B)$^{d}$ & \sci{2.67}{-7} \inv & \sci{2.67}{-7} \inv & \sci{4.5}{-15} & $<\sci{1}{-9}$ & $<\sci{1}{-7}$ \\
\bottomrule
\end{tabular*}
\begin{tablenotes}
\tnote{INSIDES: \texttt{COORDINATES = PIVOT}; Adams (A): MSC Adams 2020 (Convention~A); MuJoCo (B): MuJoCo 4.2.0 (Convention~B). $^{a}$ Swapping export conventions leaves $\rho_{P,\infty}\le\sci{2.82}{-15}$ while inflating whirl-frequency errors to $158.1$ rad/s. $^{b}$ Matched multiplier error over $T=2\pi/\Omega$ ($|\mu_{\max}|=2.311380$ at $\Omega/\omega_0=1.5$ for slender rotor). $^{c}$ Frozen \texttt{Adams/Linear} roots at $\Omega/\omega_0=1.5$ are purely imaginary ($\max\mathrm{Re}\,\lambda=\sci{9.52}{-14}$ \inv\ vs.\ $+6.325210$ \inv). $^{d}$ MuJoCo's native quaternion-tangent states already reside in the rotating body frame.}
\end{tablenotes}
\end{table}

\section{Nonholonomic benchmark bicycle: straight-line and steady-turning realization}\label{sec:bike}

\subsection{Model, verification architecture, and unified metrics}\label{sec:bike-model}

\begin{figure}[!htb]
\centering
\includegraphics[width=0.82\linewidth]{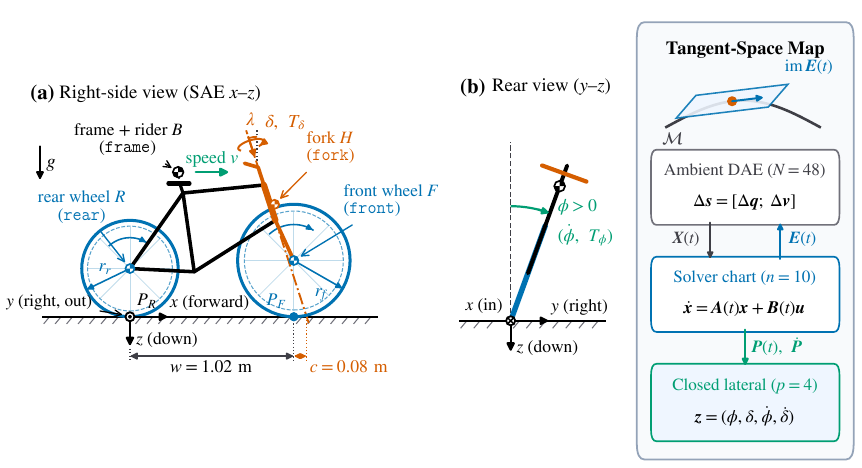}
\caption{IFToMM benchmark bicycle in the SAE $z$-down convention ($x$ forward, $y$ right, $z$ down): (a) side view showing the four rigid bodies, wheelbase $w=1.02$ m, trail $c=0.08$ m, wheel radii $r_r=0.30$ and $r_f=0.35$ m, steer tilt $\lambda=\pi/10$ rad, and steer angle/torque $(\delta,T_\delta)$; (b) rear view showing rightward lean $(\phi,\dot\phi,T_\phi)$. The right panel sketches the post-export realization from ambient coordinates through $\mathrm{im}\,\mat{E}(t)$ to lateral states ($N=48\to n=10\to p=4$).\label{fig:bike}}
\end{figure}

The IFToMM benchmark bicycle\cite{IFToMMBicycle,meijaardLinearizedDynamicsEquations2007} (Fig.~\ref{fig:bike}) consists of four rigid bodies (\texttt{rear} wheel, rear \texttt{frame} with rigid rider, front \texttt{fork} assembly, and \texttt{front} wheel) with wheelbase $w=1.02$ m, trail $c=0.08$ m, steer-axis tilt $\lambda=\pi/10$ rad ($18^\circ$), wheel radii $r_r=0.30$ m and $r_f=0.35$ m, and $g=9.81$ m/s$^2$ in SAE coordinates ($x$ forward, $y$ right, $z$ down). In global coordinates, each body carries three centroidal translations and three rotation-vector components ($n_q=24$) paired with translational and world angular velocities ($n_v=24$). Fifteen holonomic joint constraints, two contact-height constraints, and four homogeneous Pfaffian rolling constraints ($\bar{\mat{b}}=\mat{0}$) leave seven independent positions and three independent velocities ($n=10$)\cite{Xiao2026IJMSD}, with nominal wheel spins $-v/r_r$ and $-v/r_f$ about $y$ at speed $v$.

For upright straight rolling, the reduced physical state is $\mat{z}=(\phi, \delta, \dot\phi, \dot\delta)$ ($p=4$). With frame and fork orientations $\mat{R}_2,\mat{R}_3\in\mathrm{SO}(3)$, world angular rates $\boldsymbol{\omega}_2,\boldsymbol{\omega}_3$, and frame-fixed steering axis $\mat{e}_s=(\sin\lambda,0,\cos\lambda)$ ($\mat{e}_{s,\mathrm{w}}=\mat{R}_2\mat{e}_s$), the nonlinear readouts are $\phi=\mathrm{atan2}(R_{2,32},R_{2,33})$, $\delta=\mathrm{atan2}((\mat{R}_2^{\mathsf{T}}\mat{R}_3\mat{e}_x)^{\mathsf{T}}(\mat{e}_s\times\mat{e}_x),\,(\mat{R}_2^{\mathsf{T}}\mat{R}_3\mat{e}_x)^{\mathsf{T}}[\mat{e}_x-(\mat{e}_s^{\mathsf{T}}\mat{e}_x)\mat{e}_s])$, $\dot\phi=\omega_{2,x}$ (first-order exact about upright motion), and $\dot\delta=(\boldsymbol{\omega}_3-\boldsymbol{\omega}_2)^{\mathsf{T}}\mat{e}_{s,\mathrm{w}}$. The analytical reference of Meijaard et al.\cite{meijaardLinearizedDynamicsEquations2007} is
\begin{equation}
\mat{M}\ddot{\boldsymbol{\eta}}+v\,\mat{C}_1\dot{\boldsymbol{\eta}}+(g\mat{K}_0+v^2\mat{K}_2)\,\boldsymbol{\eta}=\mat{u},\qquad
\boldsymbol{\eta}=(\phi,\delta),\qquad \mat{u}=(T_\phi,T_\delta),\label{eq:bench}
\end{equation}
giving $\Aref=[\mat{0},\,\mat{I}_2;\,-\mat{M}^{-1}(g\mat{K}_0+v^2\mat{K}_2),\,-v\mat{M}^{-1}\mat{C}_1]$ and $\Bref=[\mat{0};\,\mat{M}^{-1}]$ for roll torque $T_\phi$ and internal steering torque $T_\delta$.

Five verification lines were executed single-threaded on an Intel Core Ultra 7 265KF workstation (31.6 GB RAM, 64-bit Windows, $\sim 0.11$ s per operating point): (1) a standalone 24-coordinate Newton--Euler Karush--Kuhn--Tucker oracle providing exact $\mat{A}_{\mathrm{oracle}}$ in any selector chart $(\mat{S},\mat{W})$ (matching $\mathrm{SO}(3)$ advection within $\sci{5.38}{-9}$); (2) production INSIDES\cite{Xiao2026IJMSD} (mass-scaled pivoting, complete nonholonomic derivatives) paired with a diagnostic unscaled-pivoting build configurable in \emph{incomplete} ($\dot{\bar{\mat{G}}},\mat{H}_q$ omitted), \emph{$\mat{H}_v$-only} ($\mat{H}_v$ via Eq.~\eqref{eq:Hv}, $\mat{H}_q$ omitted), and \emph{complete} modes ($\mat{H}_q,\mat{H}_v$ matching the oracle within $\sci{3.52}{-8}$); (3) three derivative paths, namely \emph{Path~K} (kinematic fourth-order Richardson on fixed $(\mat{S},\mat{W})$ at $\Delta t=\sci{2.5}{-5}$ s), \emph{Path~C2} (coarse centered differences at $\Delta t=\sci{2}{-4}$ s), and \emph{Path~CF} (oracle-free fixed-chart Richardson on $\mat{P}_{\mathrm{fixed}}(t)=\mat{C}_y(t)\boldsymbol{\Psi}^{-1}(t,t_0)$ at $\Delta t=\sci{2.0}{-5}$ s); (4) \texttt{DOP853} LTV integration ($\mathrm{rtol}=10^{-11},\mathrm{atol}=10^{-13}$) versus $\exp(\Aref t)$ and nonlinear DAE central differences ($\varepsilon=\sci{5}{-5}$ rad/s, $H_{\max}=\sci{2}{-4}$ s); and (5) symbolic SymPy Kane equations\cite{Peterson2015,Meurer2017} linearized by central tangent perturbation alongside MSC Adams 2020. Reference closure is measured by $\rho_{\mathrm{ref}}=\fro{\Pdot+\mat{P}\mat{A}_{\mathrm{exp}}-\Aref\mat{P}}/\max(1,\fro{\Aref\mat{P}})$.

\subsection{State-selection dependence and role of the map derivative}\label{sec:bike-state}

\begin{figure}[!htb]
\centering
\includegraphics[width=0.84\linewidth]{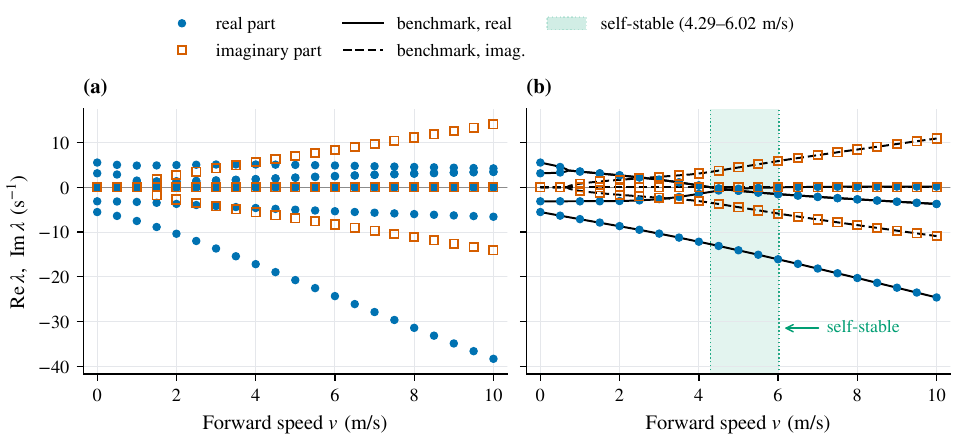}
\caption{Benchmark bicycle eigenvalues versus forward speed (diagnostic complete build, Path~K, $t_0=0.01$ s, 21 speeds): (a) raw frozen ten-state spectra and (b) realized four-state lateral spectra. Circles/solid curves denote real parts and squares/dashed curves denote imaginary parts; shading marks the $4.29$--$6.02$ m/s ($[4.292,6.024]$ m/s) self-stable speed band.\label{fig:spectra}}
\end{figure}

At $v=1$ m/s and $t_0=0.1$ s, three equivalent bicycle models selecting independent velocities $(\texttt{rear.ry},\texttt{rear.rz},\texttt{rear.y})$, $(\texttt{fork.rz},\texttt{frame.x},\texttt{fork.y})$, and mixed relative/absolute coordinates yield raw frozen four-root Euclidean errors $e_{\lambda,2}=2.67$, $\sci{6.94}{-8}$, and $\sci{1.96}{-10}$ \inv\ ($e_\lambda=2.23$ \inv\ for the first). Because the five nonzero frozen roots of the first model ($-7.46012$, $-3.27298$, $1.32927\pm 0.43382\mathrm{i}$, and $4.69656$ \inv) match the Newton--Euler oracle to all printed digits, the discrepancy stems purely from wheel spin \texttt{rear.ry} entering the state basis ($\fro{\Pdot}>0$). Along the trajectory at $v=1$ m/s, one frozen root drifts to $25.6914$ \inv\ at $t_0=1.0$ s ($22.16$ \inv\ away from the true real part $3.52696$ \inv), whereas Procedure~\ref{proc:1} recovers the exact lateral spectrum ($-7.11008$, $-3.13423$, $3.52696\pm 0.80774\mathrm{i}$ \inv) to six digits across all times and wheel phases ($\delta_{t_0}<\sci{1}{-9}$, $\rho_{P,\infty}\le\sci{7.01}{-12}$). Across $v\in[0,10]$ m/s, including the weave--capsize self-stable band $4.29$--$6.02$ m/s ($[4.292,6.024]$ m/s\cite{meijaardLinearizedDynamicsEquations2007}; Fig.~\ref{fig:spectra}), frozen errors grow from $\le\sci{3.2}{-11}$ \inv\ at $v=0$ ($\Pdot=\mat{0}$) to $13.72$ \inv\ (unscaled pivoting, $\fro{\Pdot}=\sci{5.15}{3}$) and $9.32$ \inv\ (production pivoting, $\fro{\Pdot}=127$) at 10 m/s. Retaining $\Pdot$ reconciles the entire speed range to $e_\lambda\le\sci{3.81}{-8}$ \inv\ (Table~\ref{tab:bike_unified}), whereas omitting $\Pdot$ ($\mat{P}\mat{A}\mat{P}^{+}$) leaves $0.433$--$12.0$ \inv\ errors.

\subsection{Diagnostic derivative controls and \texorpdfstring{$\mathrm{E}(2)=\mathrm{SE}(2)\rtimes\mathbb{Z}_2$}{E(2) = SE(2) semidirect Z2} symmetry mechanism}\label{sec:bike-control}

\begin{figure}[!htb]
\centering
\includegraphics[width=0.84\linewidth]{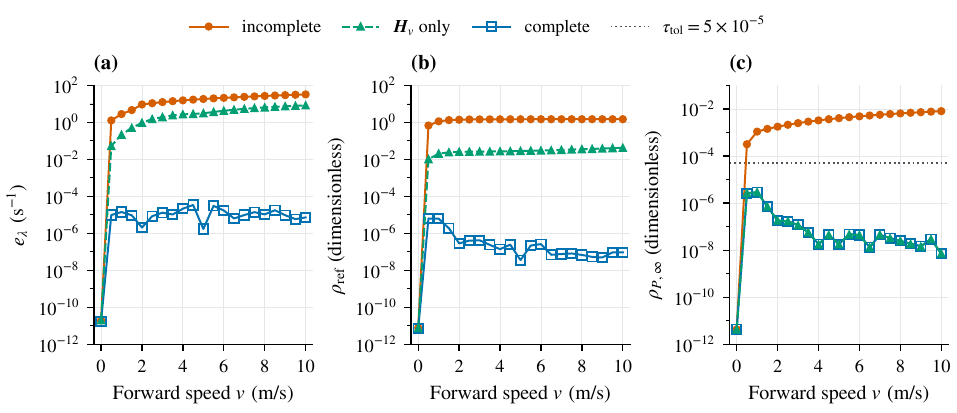}
\caption{Diagnostic nonholonomic-derivative controls (incomplete, $\mat{H}_v$ only, complete) of the benchmark bicycle across $v\in[0,10]$ m/s ($t_0=0.01$ s, Path~K): (a) eigenvalue error $e_\lambda$, (b) reference closure $\rho_{\mathrm{ref}}$, and (c) scale-invariant residual $\rho_{P,\infty}$. For $v\ge 0.5$ m/s, $\rho_{P,\infty}$ isolates the incomplete mode at all speeds, whereas $\mat{H}_v$-only overlaps the complete mode due to $\mathrm{E}(2)=\mathrm{SE}(2)\rtimes\mathbb{Z}_2$ decoupling.\label{fig:control}}
\end{figure}

Comparing the three diagnostic modes across $v\in[0.5,10]$ m/s (Fig.~\ref{fig:control} and Table~\ref{tab:bike_unified}; all three coincide within $\sci{1.74}{-11}$ \inv\ at $v=0$) reveals two complementary structural phenomena. First, in the \emph{incomplete} mode at $v=0.5$ m/s and $t_0=0.01$ s ($e_\lambda=1.29$ \inv), unweighted $\rho_P$ drops to $\sci{6.33}{-5}$, and rescaling $(\phi,\delta)$ to milliradians ($\mat{D}_z=\mathrm{diag}(10^3,10^3,1,1)$) artificially depresses $\rho_P$ to $\sci{1.60}{-7}$; by contrast, $\rho_{P,\infty}=\sci{3.19}{-4}$ (spanning $[\sci{3.19}{-4},\sci{8.12}{-3}]$ at $t_0=0.01$ s and $[\sci{3.23}{-3},\sci{4.71}{-2}]$ at $t_0=0.1$ s) remains invariant under $\mat{D}_z$ to $\le\sci{8.7}{-17}$ and separates cleanly from the \emph{complete} mode ($\le\sci{2.90}{-6}$). Second, the \emph{$\mat{H}_v$-only} mode passes closure ($\rho_{P,\infty}\in[\sci{7.19}{-9},\sci{2.92}{-6}]$, overlapping the complete curve in Fig.~\ref{fig:control}c) despite $e_\lambda$ reaching $8.39$ \inv\ at $t_0=0.01$ s and $42.1$ \inv\ at $t_0=0.1$ s.

This closure blind spot follows from sagittal reflection parity ($\mathbb{Z}_2$: $y\mapsto -y$) and planar Euclidean invariance ($\mathrm{SE}(2)$), forming $\mathrm{E}(2)=\mathrm{SE}(2)\rtimes\mathbb{Z}_2$. Under $y\mapsto -y$, the 10-state tangent space splits into four even longitudinal/spin states ($\Delta x, \Delta\theta_r, \Delta\theta_f, \Delta v_x$) and six odd lateral/pose states ($\mat{z}$ plus $\Delta y, \Delta\psi$), so $\ker\mat{P}$ ($\dim=6$) is spanned by the four even states and $(\Delta y, \Delta\psi)$. When $\mat{H}_v$ is retained, omitting $\mat{H}_q$ preserves $\mat{A}$-invariance of $\ker\mat{P}$ because $\mathbb{Z}_2$ parity blocks even states from entering odd lateral accelerations, $(\Delta x,\Delta y)$ are cyclic, and at upright zero-steer trim ($\phi=\delta=0$) a yaw perturbation $\Delta\psi$ keeps both wheel axles horizontal without slip ($\mat{H}_q\Delta\psi=\mat{0}$). Indeed, at $v=5$ m/s and $t_0=0.1$ s, $\fro{\mat{H}_q\mat{Q}_X}=19.92$ globally whereas $\fro{\mat{H}_q\mat{Q}_X\mat{N}_{\ker}}=\sci{9.87}{-8}$ on an orthonormal basis $\mat{N}_{\ker}$ of $\ker\mat{P}$. Omitting $\mat{H}_q$ thus corrupts the $4\times 4$ lateral stiffness block internally without leaking $\ker\mat{P}$ into $\dot{\mat{z}}$, demonstrating why Step~5 closure must be paired with Step~7 dynamical checks.

\subsection{Chart regularity, unified multi-mode and cross-code validation, and time-domain checks}\label{sec:bike-prod}

Table~\ref{tab:bike_unified} consolidates the straight-running validation across INSIDES production coordinate options, diagnostic controls, SymPy Kane equations, and MSC Adams 2020. In an extended 1,092-run chart-regularity sweep across 39 speeds ($0:0.5:10$ and $9.0:0.05:10.0$ m/s), $\varphi_0\in\{0,0.4\}$ rad, and $t_0\in\{0.01,0.1,0.5,1.0\}$ s, unscaled pivoting encounters five nearly singular velocity charts near $9.5$ m/s with $\sigma_{\min}([\mat{J}_h\boldsymbol{\Gamma};\,\bar{\mat{G}};\,\mat{W}])\in[\sci{6.49}{-18},\sci{7.98}{-17}]\sim 10^{-17}$, all intercepted by Step~2's $10^{-6}$ threshold. Mass-scaled pivoting (\texttt{COORDINATES = PIVOT}), by contrast, completes all 312 runs without failure across 36 selector switches with $\min\sigma_{\min}=0.108$. Under \texttt{COORDINATES = MASS} (462 Path~CF runs), naive differentiation of $\mat{C}_y(t)$ violates Convention~A, inflating $e_\lambda$ to $6.64$--$9.44$ \inv\ and $\rho_{P,\infty}$ to $\sci{6.23}{-2}$--$0.183$ (rejected by Step~5), whereas fixed-chart $\boldsymbol{\Psi}(t,t_0)=\mat{X}(t_0)\mat{E}(t)$ restores $e_\lambda\le\sci{3.97}{-8}$ \inv\ across 312 Path~K runs ($\le\sci{3.99}{-8}$ \inv\ under Path~CF), matching \texttt{PIVOT} and \texttt{INDEPENDENT\_STATES} within $\sci{6.49}{-9}$.

Finite-difference step-size sweeps over $\Delta t\in[\sci{6.25}{-6},\sci{1.28}{-2}]$ s confirm second-order convergence slopes ($2.00$--$2.06$) for centered differences and fourth-order slopes ($3.98$--$4.03$) for Richardson extrapolation down to the $\sim 10^{-9}$ roundoff floor. In the time domain at $v=1$ m/s, cubic-spline LTV propagation of exported $(\mat{A}(t),\mat{C}_y(t))$ over $[0,0.5]$ s ($\Delta t_s=0.00625$ s, unit initial lean-rate perturbation) achieves a peak steer-rate error $|\Delta\dot\delta|/\dot\phi_0=\sci{2.38}{-7}$ against $\exp(\Aref t)$ and $\sci{2.23}{-5}$ against nonlinear DAE central differences. Across external implementations (Table~\ref{tab:bike_unified}), production INSIDES matches symbolic SymPy Kane linearization within relative Frobenius error $\sci{2.44}{-10}$ (the $\sci{4.72}{-9}$ offset from Meijaard et al.\cite{meijaardLinearizedDynamicsEquations2007} reflects printed benchmark rounding), while MSC Adams 2020 matches within $\sci{3.12}{-6}$ \inv\ at $v=0$ (\texttt{Adams/Linear}) and relative $L_2\le\sci{1.66}{-4}$ across $v\in[0,10]$ m/s in 14-state nonlinear \texttt{GSTIFF/SI2} perturbations. All three production modes yield input errors $\fro{\Bphys-\Bref}/\fro{\Bref}\le\sci{2.10}{-14}$ and $0.01$--$10$ Hz transfer-function errors $e_{\mathrm{TF}}\le\sci{8.28}{-8}$, whereas omitting velocity-row input projection incurs a $98.4\%$ $\mat{B}$-matrix error.

\begin{table}[!htb]
\caption{Unified straight-running benchmark bicycle validation across INSIDES coordinate modes, diagnostic derivative controls, SymPy Kane equations, and MSC Adams 2020 ($v\in[0,10]$ m/s).\label{tab:bike_unified}}
\centering
\scriptsize\setlength{\tabcolsep}{1.3pt}
\begin{tabular*}{\linewidth}{@{\extracolsep{\fill}}lcccccc@{}}
\toprule
Mode / solver & Runs ($\min\sigma_{\min}$) & Frz.\ $e_\lambda$ & Rz.\ $e_\lambda$ & Max $\rho_{P,\infty}$ & Rel.\ $\mat{B}$ & $e_{\mathrm{TF}}$ / check \\
\midrule
\texttt{PIVOT} (Path~K)$^{a}$ & $312/312$ ($0.108$) & 9.32 & \sci{3.81}{-8} & \sci{1.42}{-9}$^{a}$ & \sci{2.07}{-14}$^{a}$ & Kane \sci{2.44}{-10} \\
\texttt{PIVOT} (Path~CF) & $42/42$ ($0.108$) & $9.32/5.70$ & $(3.81/3.79)\!\times\!10^{-8}$ & \sci{1.31}{-9}$^{a}$ & \sci{2.07}{-14} & $\le\sci{8.28}{-8}$ \\
\texttt{MASS} (fixed $\boldsymbol{\Psi}$)$^{b}$ & $42/42$ ($>0.1$) & $1.49/8.35$ & $(3.72/3.99)\!\times\!10^{-8}$ & \sci{1.63}{-9}$^{b}$ & \sci{2.05}{-14} & $\le\sci{8.21}{-8}$ \\
\texttt{MASS} (naive $\dot{\mat{C}}_y$)$^{b}$ & $42/42$ (--) & $1.49/8.35$ & $6.64/9.44$ & $\sci{6.23}{-2}/0.183$ & -- & rej.\ (Step~5) \\
\texttt{INDEP\_STATES}$^{b}$ & $312/312$ (--) & \sci{3.80}{-8} & \sci{3.80}{-8} & 0 (direct) & \sci{2.10}{-14} & $\le\sci{8.10}{-8}$ \\
\midrule
Diag.\ complete$^{c}$ & $151/156$ ($10^{-17}$) & 13.72 & \sci{2.70}{-4}$^{c}$ & \sci{2.90}{-6} & \sci{2.22}{-14} & $\le\sci{1.91}{-5}$ \\
Diag.\ $\mat{H}_v$-only$^{c}$ & $20/20$ ($0.01$ s) & -- & 8.39 ($42.1$) & \sci{2.92}{-6} & -- & $\rho_{\mathrm{ref}}\le\sci{4.26}{-2}$ \\
Diag.\ incomplete$^{c}$ & $20/20$ ($0.01$ s) & -- & 32.9 & \sci{8.12}{-3} & 0.984$^{d}$ & $\le 7.37$$^{d}$ \\
\midrule
SymPy Kane (5 spds) & $5/5$ (analytic) & -- & \sci{3.80}{-8} & 0 ($p=4$) & -- & $e_A=\sci{4.72}{-9}$ \\
MSC Adams 2020$^{e}$ & $1+5$ runs & \sci{3.12}{-6} & -- & -- & -- & $L_2\le\sci{1.66}{-4}$ \\
\bottomrule
\end{tabular*}
\begin{tablenotes}
\tnote{Errors $e_\lambda$ are in \inv; Rel.\ $\mat{B}=\fro{\Bphys-\Bref}/\fro{\Bref}$ and $0.01$--$10$ Hz $e_{\mathrm{TF}}$ use $t_0=0.01$ s across 21 speeds (production \texttt{PIVOT}/\texttt{MASS}/\texttt{INDEP\_STATES}) or $v\in\{1,5,10\}$ m/s (diagnostic); dual entries $a/b$ denote $t_0=0.01/0.1$ s (21 speeds each). $^{a}$ Path~K \texttt{PIVOT} (39 speeds, 36 switches, $\delta_{\mathrm{adj}}=1.000000005$) lists $\max\rho_P^{\mathrm{unw}}$ and shares $\Bphys=\mat{P}(t_0)\mat{B}(t_0)$ with Path~CF at $t_0=0.01$ s; Path~CF \texttt{PIVOT} gives $\rho_{P,\infty}\le\sci{1.31}{-9}$ at $t_0=0.01$ s ($\rho_P^{\mathrm{unw}}=\sci{1.42}{-9}/\sci{5.76}{-9}$ at $t_0=0.01/0.1$ s). $^{b}$ Fixed-chart \texttt{MASS} (Convention~A) achieves $\rho_{P,\infty}\le\sci{1.63}{-9}$ at $t_0=0.01$ s ($\rho_P^{\mathrm{unw}}=\sci{1.16}{-9}/\sci{3.64}{-9}$) and $e_\lambda\le\sci{3.97}{-8}$ \inv\ across 312 Path~K runs ($\delta_{\mathrm{adj}}=1.000000088$); \texttt{INDEP\_STATES}: \texttt{INDEPENDENT\_STATES = 1, 2}. $^{c}$ Across 39 speeds, five singular charts near $9.5$ m/s ($\sigma_{\min}\in[\sci{6.49}{-18}, \sci{7.98}{-17}]$) are excluded ($151/156$ complete max $e_\lambda=\sci{2.70}{-4}$ \inv; $t_0=0.01$ s 20-speed complete max is $\sci{3.46}{-5}$ \inv); at $t_0=0.1$ s (19 speeds), $\mat{H}_v$-only reaches $42.1$ \inv\ ($\rho_{P,\infty}\le\sci{1.29}{-8}$) and incomplete reaches $\rho_{P,\infty}=\sci{4.71}{-2}$. $^{d}$ Unprojected $\mat{B}$ (projecting $\mat{B}$ gives $\sci{2.22}{-14}$ and $e_{\mathrm{TF}}\le 3.97$). $^{e}$ $v=0$ \texttt{Adams/Linear} and 5-speed \texttt{GSTIFF/SI2} perturbations.}
\end{tablenotes}
\end{table}

\subsection{Steady circular turning: broken \texorpdfstring{$\mathbb{Z}_2$}{Z2} parity, \texorpdfstring{Proposition~\ref{prop:approx}}{Proposition 3} bounds, and \texorpdfstring{$p=4\to 5$}{p = 4 to 5} re-closure}\label{sec:bike-turn}

\begin{figure}[!htb]
\centering
\includegraphics[width=0.85\linewidth]{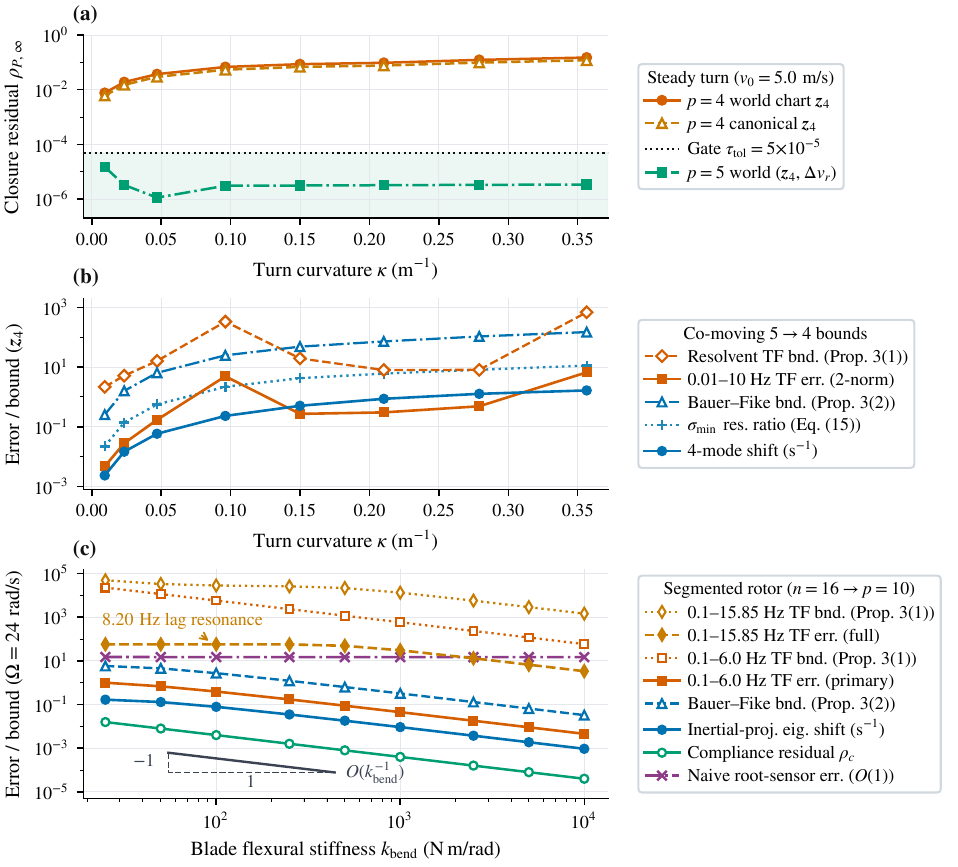}
\caption{Validation of Proposition~\ref{prop:approx} on steady-turning bicycle cornering and flexible-blade truncation: (a) turning-bicycle residual $\rho_{P,\infty}$ versus curvature $\kappa$ at $v_0=5.0$ m/s for $\mat{z}_4$ (world chart and canonical basis) and re-closed $\mat{z}_5=(\mat{z}_4,\Delta v_r)$; (b) modal shift and $0.01$--$10$ Hz frequency-response error of $\mat{z}_4$ versus the Eq.~\eqref{eq:modal_res} singular-value, Bauer--Fike, and resolvent bounds; (c) segmented flexible-blade rotor ($n=16\to p=10$, $\Omega=24$ rad/s) showing $O(k_{\mathrm{bend}}^{-1})$ decay of modal and $0.1$--$6.0$ Hz errors under reactionless inertial projection (plus the $0.1$--$15.85$ Hz curve across the $8.20$ Hz lag resonance) versus $O(1)$ failure of naive root sensors.\label{fig:turn}}
\end{figure}

Along steady circular turns at forward rolling speed $v_0=-r_r\dot\theta_{r,0}=5.0$ m/s and steer angle $\delta_0\in[0, 0.30]$ rad\cite{BasuMandal2007,Escalona2008}, nonzero trim lean $\phi_0\in[0^\circ, 36.25^\circ]$ and yaw rate $\dot\psi_0$ (curvature $\kappa=\dot\psi_0/v_0\in[0, 0.3565]$ m$^{-1}$) physically break sagittal $\mathbb{Z}_2$ parity. Linearizing the symbolic constrained Kane DAE in a 10-state world-velocity chart $(\dot x_R, \dot\phi, \dot\delta)$ along the orbiting trajectory $\psi_0(t)=\dot\psi_0 t$ tests both Proposition~\ref{prop:approx} and state augmentation (Table~\ref{tab:turn} and Fig.~\ref{fig:turn}a,b).

\begin{table}[!htb]
\caption{Steady-turning benchmark bicycle at $v_0=5.0$ m/s across representative steer angles: broken-$\mathbb{Z}_2$ non-closure of $p=4$ lateral states $\mat{z}_4$ in the 10-state world chart ($\rho_{P,\infty}^{\mathrm{world}}$) and 5-state co-moving canonical basis ($\rho_{P,\infty}^{\mathrm{can}}$), Proposition~\ref{prop:approx} bounds on the $5\to 4$ reduction, and world-chart re-closure for $\mat{z}_5=(\mat{z}_4,\Delta v_r)$.\label{tab:turn}}
\centering
\scriptsize\setlength{\tabcolsep}{1.8pt}
\begin{tabular*}{\linewidth}{@{\extracolsep{\fill}}rrrrrrrrrr@{}}
\toprule
\multicolumn{4}{c}{Steady-turn trim} & \multicolumn{3}{c}{Closure residual $\rho_{P,\infty}$} & \multicolumn{3}{c}{Canonical $5\to 4$ reduction} \\
\cmidrule(r){1-4}\cmidrule(lr){5-7}\cmidrule(l){8-10}
$\delta_0$ & $\phi_0$ & $\kappa$ & $T_{\delta 0}$ & World & Can. & World & Shift/BF & TF & Duhamel \\
(rad) & ($^\circ$) & (m$^{-1}$) & (N\,m) & ($\mat{z}_4$) & ($\mat{z}_4$) & ($\mat{z}_5$) & (\inv)$^{a}$ & err.$^{b}$ & err./bnd. \\
\midrule
0.000 &  0.00 & 0.0000 &  0.000 & \sci{8.2}{-31}  & 0              & \sci{8.2}{-31} & 0/0                  & \sci{7.0}{-15} & 0/0 \\
0.010 &  1.36 & 0.0093 & $-0.022$ & \sci{7.67}{-3} & \sci{6.08}{-3} & \sci{1.50}{-5} & \sci{2.35}{-3}/0.255 & \sci{4.72}{-3} & 0.00171/0.0204 \\
0.050 &  6.80 & 0.0470 & $-0.101$ & \sci{3.74}{-2} & \sci{2.96}{-2} & \sci{1.12}{-6} & 0.0586/6.43          & 0.171          & 0.0402/0.490 \\
0.100 & 13.51 & 0.0962 & $-0.147$ & \sci{6.83}{-2} & \sci{5.42}{-2} & \sci{3.06}{-6} & 0.232/24.8           & 4.91           & 0.128/1.76 \\
0.150 & 20.01 & 0.1499 & $-0.090$ & \sci{8.65}{-2} & \sci{6.86}{-2} & \sci{3.12}{-6} & 0.506/48.4           & 0.271          & 0.178/3.50 \\
0.200 & 26.12 & 0.2103 & $+0.096$ & \sci{9.70}{-2} & \sci{7.70}{-2} & \sci{3.20}{-6} & 0.867/72.5           & 0.304          & 0.130/5.56 \\
0.300 & 36.25 & 0.3565 & $+0.533$ & 0.151          & 0.120          & \sci{3.38}{-6} & 1.657/149            & 6.67           & 0.418/7.15 \\
\bottomrule
\end{tabular*}
\begin{tablenotes}
\tnote{$^{a}$ Maximum shift and Eq.~\eqref{eq:bf} Bauer--Fike (BF) bound across the four dynamic lateral modes of $\mat{A}_{5,\mathrm{can}}$ ($|\lambda_j|>10^{-4}$ \inv, dimensionless projection $\ge 0.809$); the fifth neutral speed-trim root ($\lambda_5\approx 0$) also satisfies Eq.~\eqref{eq:bf} across all turns (distance $[0.00523,0.908]$ vs.\ bound $[1.55,463]$ \inv). $^{b}$ $\sup_{f\in[0.01,10]\,\mathrm{Hz}}\|\mat{G}_5(\mathrm{i}2\pi f)-\mat{G}_4(\mathrm{i}2\pi f)\|_2$, bounded everywhere by Eq.~\eqref{eq:resolvent} (e.g., $6.67\le 688$ at $\delta_0=0.300$ rad); $1$ s Duhamel horizon bounded by Eq.~\eqref{eq:bound}.}
\end{tablenotes}
\end{table}

Three findings emerge from Table~\ref{tab:turn} and Fig.~\ref{fig:turn}a,b. First, raw frozen 10-state world-chart eigenvalues deviate by up to $0.432$ \inv, while steady trim reproduces the hands-free turning bifurcation ($T_{\delta 0}=0$ between $\delta_0=0.15$ and $0.20$ rad, $\phi_0\approx 23^\circ$)\cite{BasuMandal2007}. Second, for $\mat{z}_4=(\Delta\phi, \Delta\delta, \Delta\dot\phi, \Delta\dot\delta)$, non-closure rises smoothly with $\kappa$ to $\rho_{P,\infty}^{\mathrm{world}}=0.151$ versus $\rho_{P,\infty}^{\mathrm{can}}=0.120$ at $\kappa=0.3565$ m$^{-1}$, illustrating chart dependence when $\RP\neq\mat{0}$ (Proposition~\ref{prop:scale}(1)). Shallow turning ($\kappa=0.0093$ m$^{-1}$, $\phi_0=1.36^\circ$) incurs only $\sci{2.35}{-3}$ \inv\ modal shift and $\sci{4.72}{-3}$ transfer-function error, whereas tight turning ($\kappa\ge 0.096$ m$^{-1}$) couples lean/steer with speed to destabilize spiral/capsize ($\max\mathrm{Re}\,\lambda_5\in[+0.073,+0.705]$ \inv) and shifts $\mat{z}_4$ roots by up to $1.657$ \inv; across all curvatures, the resolvent and modal residual identities in Eqs.~\eqref{eq:resolvent}--\eqref{eq:modal_res} hold to $\le\sci{4.5}{-14}$, and Eqs.~\eqref{eq:bound}, \eqref{eq:resolvent}, and~\eqref{eq:modal_res}--\eqref{eq:bf} bound every Duhamel trajectory, frequency-response, and modal error, respectively. Third, appending forward rolling-speed perturbation $\Delta v_r=-r_r\Delta\dot\theta_r$ ($p=5$) leaves only cyclic pose/phase coordinates in $\ker\mat{P}_5$, restoring exact closure ($\rho_{P,\infty}^{\mathrm{world}}(\mat{z}_5)\le\sci{1.50}{-5}<\tau_{\mathrm{tol}}$, $\delta_{t_0}\le\sci{2.72}{-7}$) across all turns.

\section{Rigid--flexible rotorcraft with closed-loop swashplate mechanism}\label{sec:rotorcraft}

This section scales post-linearization realization to spatial closed-loop and flexible bladed mechanisms across three stages: (1) a three-engine Coleman ground-resonance benchmark with open-source Exudyn~1.14.6\cite{Gerstmayr2024Exudyn}, (2) segmented inextensible flexible-blade truncation verifying $O(k_{\mathrm{bend}}^{-1})$ decay under Eq.~\eqref{eq:inertial_proj}, and (3) a 118-state (265-coordinate, nine-element 3D Timoshenko-beam) flexible-wing rotorcraft with four closed-loop swashplate linkages.

\subsection{Three-engine Coleman mechanical ground-resonance benchmark}\label{sec:coleman_exudyn}

Consider a three-bladed soft-in-plane rotor on an isotropic compliant pylon ($M_h=2.0$ kg, $K_h=600$ N/m, $C_h=0.15$ N\,s/m, translations $x_h,y_h$), where each rigid blade ($m_b=0.80$ kg, $I_{b,\mathrm{cm}}=0.024$ kg\,m$^2$, hinge offset $e=0.10$ m, $L_{\mathrm{cm}}=0.30$ m) carries a rotating lead--lag spring-damper at lever arm $d_{\mathrm{sp}}=0.05$ m ($K_{\mathrm{sp}}=1600$ N/m, $C_{\mathrm{sp}}=0.20$ N\,s/m; effective $k_\zeta=4.0$ N\,m/rad, $\omega_{\zeta 0}=6.455$ rad/s). Across $\Omega\in[0,48]$ rad/s, coalescence of the regressive lag whirl $|\omega_\zeta-\Omega|$ with the $\approx 11.8$ rad/s pylon mode triggers Coleman mechanical ground resonance\cite{Coleman1958} above $\Omega=19.20$ rad/s, peaking continuously at $\max\mathrm{Re}\,\lambda=+2.0337$ \inv\ at $\Omega=27.86$ rad/s ($+1.98175$ \inv\ on the sampled grid at $\Omega=26$ rad/s) before exiting the main pocket above $38.73$ rad/s into a weak supercritical rotating-damping tail ($+0.00514$ and $+0.00275$ \inv\ at $42$ and $48$ rad/s).

Three implementations were compared at $t_0=0.03$ s ($\Delta t=\sci{2}{-4}$ s) over 11 speeds $\Omega\in[0, 48]$ rad/s (Fig.~\ref{fig:rotor_res}a): (1) an exact SymPy Euler--Lagrange reference in the 10 non-rotating coordinates $\mat{z}_{10}=(x_h, y_h, \zeta_0, \zeta_{1c}, \zeta_{1s}, \dot x_h, \dot y_h, \dot\zeta_0, \dot\zeta_{1c}, \dot\zeta_{1s})$; (2) Exudyn~1.14.6\cite{Gerstmayr2024Exudyn} (15 global \texttt{ODE2} coordinates, 10 holonomic constraints, Convention-A QR pivoting on \texttt{ComputeJacobianAE} with speed-switching pivot columns, plus built-in \texttt{ComputeODE2Eigenvalues}); and (3) 3D constrained INSIDES under \texttt{PIVOT} and \texttt{MASS} using $\mat{P}_{\mathrm{MBC},10}(t)$ assembled via Eq.~\eqref{eq:P_mbc} from 13 world-frame outputs. Both Exudyn's static-nullspace routine \texttt{ComputeODE2Eigenvalues} and INSIDES's frozen \texttt{MASS} spectrum report $\max\mathrm{Re}\,\lambda\in[-0.0026, -0.0023]$ \inv\ across the instability band (frozen Exudyn QR-KKT roots err by up to $49.16$ \inv), missing ground resonance entirely. Procedure~\ref{proc:1} under Convention~A recovers all 10 analytical Coleman roots across all 11 speeds within $e_\lambda\le\sci{4.71}{-3}$ \inv\ in Exudyn ($\sci{1.29}{-4}$ and $\sci{2.84}{-4}$ \inv\ at $\Omega=24, 26$ rad/s) and $e_\lambda\le\sci{2.94}{-3}$ \inv\ in INSIDES (\texttt{PIVOT} and fixed-chart \texttt{MASS}), whereas naive unfixed \texttt{MASS} errs by $5.29$--$22.94$ \inv.

\subsection{Inextensible flexible-blade bending truncation and \texorpdfstring{$O(k_{\mathrm{bend}}^{-1})$}{O(1/k\_bend)} error decay}\label{sec:flex_trunc}

Replacing each rigid blade by two inextensible segments ($L_1=L_2=0.30$ m, $m_1=m_2=0.40$ kg, $I_1=I_2=0.003$ kg\,m$^2$) joined at $r=0.40$ m by an elastic hinge ($k_{\mathrm{bend}}\in[25,10^4]$ N\,m/rad, $c_{\mathrm{bend}}=2\times 10^{-4}k_{\mathrm{bend}}$) yields an exact 16-state Coleman model ($\mat{u}=(F_x,F_y)$) evaluated at $\Omega=24.0$ rad/s. In the $n=16\to p=10$ reduction (Fig.~\ref{fig:turn}c), naive root-hinge sensors $\mat{q}_1=(x_h, y_h, \zeta_0, \zeta_{1c}, \zeta_{1s})$ retain internal bending reactions, leaving an $O(1)$ compliance residual ($0.93\to 0.87$), a $14.82$--$15.07$ \inv\ modal error, and a false stable exponent ($\max\mathrm{Re}\,\lambda=-0.0113$ vs.\ true $+1.805\to +1.796$ \inv). Conversely, the reactionless inertial projection $\bar{\mat{q}}_1=\mat{q}_1+\mat{M}_{11}^{-1}\mat{M}_{12}\mat{q}_2$ of Eq.~\eqref{eq:inertial_proj} in compliance coordinates $(\check{\mat{q}}_2,\dot{\check{\mat{q}}}_2)=(k_{\mathrm{bend}}/k_{\mathrm{ref}})(\mat{q}_2,\dot{\mat{q}}_2)$ ($k_{\mathrm{ref}}=10$ N\,m/rad) yields monotonic $O(k_{\mathrm{bend}}^{-1})$ decay (slope $-1$) across $k_{\mathrm{bend}}\in[25,10^4]$ N\,m/rad for the compliance residual ($\sci{1.57}{-2}\to\sci{3.99}{-5}$), 10-mode shift ($0.168\to\sci{9.41}{-4}$ \inv), Bauer--Fike bound ($5.84\to\sci{3.28}{-2}$ \inv; Eq.~\eqref{eq:modal_res} verified to $\le\sci{4.49}{-13}$), and $0.1$--$6.0$ Hz transfer-function error ($1.00\to\sci{4.55}{-3}$; Eq.~\eqref{eq:resolvent} verified to $\le\sci{1.04}{-12}$). Extending the band to $0.1$--$15.85$ Hz across the lightly damped $8.20$ Hz progressive lag mode ($\mathrm{Re}\,\lambda\approx -0.0159$ \inv) keeps peak errors at $57.5$--$57.0$ while the pole shift exceeds the modal half-width ($k_{\mathrm{bend}}\le 250$ N\,m/rad) before entering $O(k_{\mathrm{bend}}^{-1})$ decay ($49.0\to 3.36$ for $k_{\mathrm{bend}}\ge 500$ N\,m/rad), bounded everywhere by Eq.~\eqref{eq:resolvent}. In raw uncondensed radian coordinates, $\mat{D}_x$ in Eq.~\eqref{eq:Dx} undoes compliance weighting and reports $\rho_{P,\infty}=0.2280>\tau_{\mathrm{tol}}$ on $\bar{\mat{q}}_1$ ($[0.995,1.000]$ on naive sensors), flagging uncondensed elasticity.

\subsection{Large-scale 118-state 3D flexible-wing and four-loop swashplate rotorcraft}\label{sec:flex118}

\begin{figure}[!htb]
\centering
\includegraphics[width=0.82\linewidth]{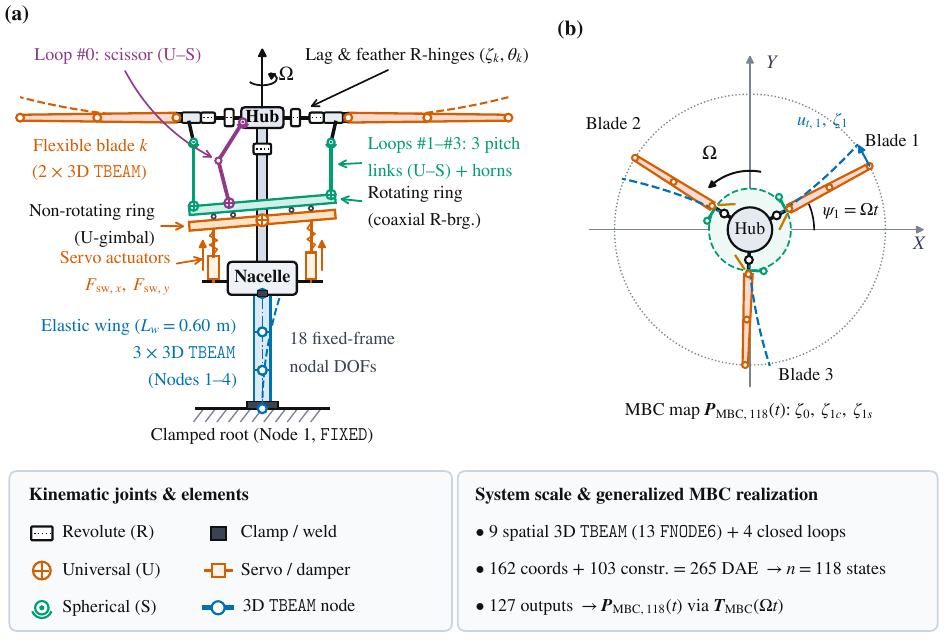}
\caption{Schematic of the 118-state (265-coordinate, nine-element 3D \texttt{TBEAM}) closed-loop flexible rotorcraft: (a) side elevation showing the 3-element \texttt{TBEAM} wing, nacelle, universal-gimbaled swashplate with actuators $(F_{\mathrm{sw},x},F_{\mathrm{sw},y})$, scissor driver (Closed Loop~\#0), lead--lag and feathering hinges with three spatial (U)--(S) pitch links (Closed Loops~\#1--\#3), and 2-element 3D \texttt{TBEAM} blades; (b) top view illustrating the non-rotating generalized MBC map $\mat{P}_{\mathrm{MBC},118}(t)$.\label{fig:rotor_schem}}
\end{figure}

Figure~\ref{fig:rotor_schem} shows the spatial rigid--flexible rotorcraft modeled in INSIDES: (i) a clamped three-element 3D Timoshenko-beam (\texttt{TBEAM}) wing ($L_w=0.60$ m, $E=3.5$ GPa, $\rho=2700$ kg/m$^3$, $A=\sci{6.0}{-4}$ m$^2$, $I_{yy}=I_{zz}=\sci{2.2}{-8}$ m$^4$, $\beta=\sci{2}{-5}$ s, 18 free nodal DOFs) carrying a $0.80$ kg nacelle; (ii) four spatial closed kinematic loops comprising a universal-gimbaled non-rotating swashplate ($0.25$ kg, actuator spring-dampers $K=\sci{4}{4}$ N/m, $C=120$ N\,s/m, inputs $\mat{u}=(F_{\mathrm{sw},x},F_{\mathrm{sw},y})$), a coaxial rotating swashplate ($0.20$ kg) driven through a \texttt{UNIVERSAL}--\texttt{SPHERICAL} scissor link (\emph{Closed Loop~\#0}), and three \texttt{UNIVERSAL}--\texttt{SPHERICAL} pitch links ($0.04$ kg, horn offset $0.06$ m, \emph{Closed Loops~\#1--\#3}) driving radial feathering cuffs ($0.10$ kg) on lead--lag hinges ($0.10$ kg, $e=0.10$ m, $K_{\mathrm{lag}}=1600$ N/m, $C_{\mathrm{lag}}=0.08$ N\,s/m); and (iii) three welded two-element 3D \texttt{TBEAM} blades ($R_{\mathrm{tip}}=0.70$ m, $E_b=200$ GPa, $\rho_b=4200$ kg/m$^3$, $A=\sci{4.5}{-4}$ m$^2$, $I_{yy}=\sci{1.5}{-8}$ m$^4$, $I_{zz}=\sci{3.0}{-8}$ m$^4$, $\beta=\sci{3}{-5}$ s; 13 local DOFs per blade). The nine spatial \texttt{TBEAM} elements and four loops assemble $162$ configuration coordinates and $103$ holonomic constraints ($265$ solver DAE coordinates), leaving $n=118$ independent states (20 fixed-frame plus $3\times 13$ rotating coordinates and 59 velocities). The $118\times 118$ non-rotating map $\mat{P}_{\mathrm{MBC},118}(t)$ ($\mathrm{cond}\approx\sci{3.28}{3}$ at $\Omega=28$ rad/s) is built post-export via Eq.~\eqref{eq:P_mbc} from 127 world-frame \texttt{PLANT\_OUTPUT} channels without solver-kernel access.

\begin{figure}[!htb]
\centering
\includegraphics[width=0.86\linewidth]{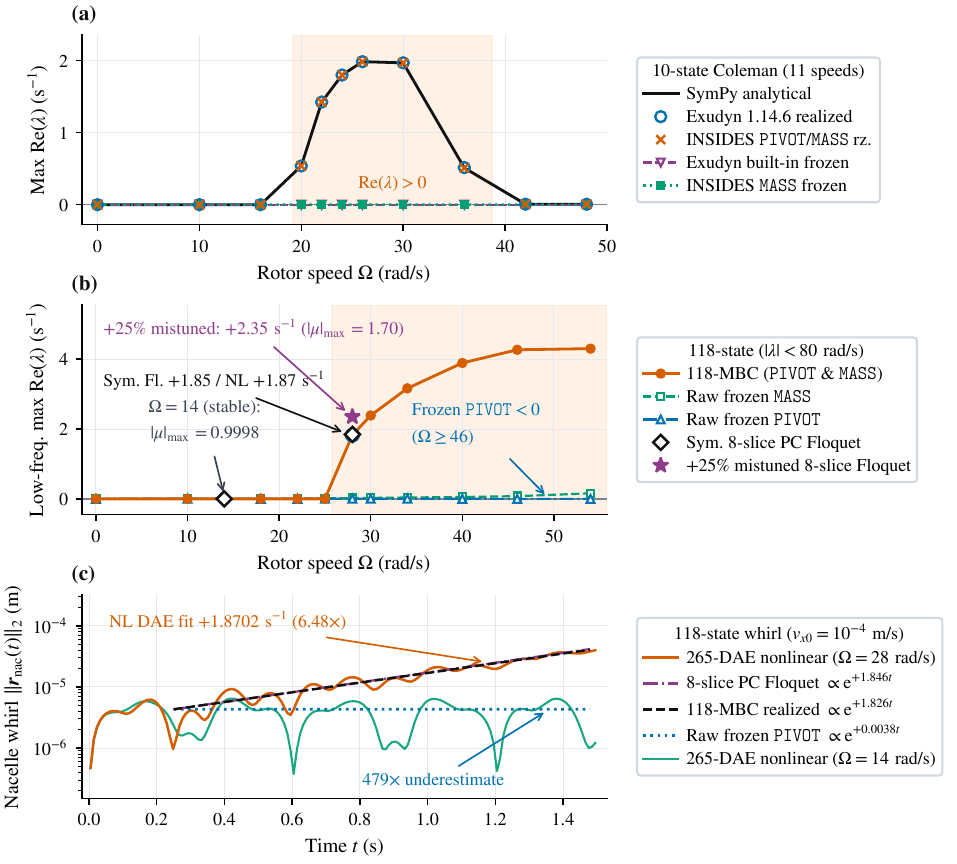}
\caption{Ground-resonance stability of the 10-state Coleman and 118-state rigid--flexible rotorcraft models (shaded bands mark instability): (a) three-engine 10-state Coleman growth rate comparing SymPy and realized Exudyn~1.14.6 / INSIDES spectra against frozen spectra; (b) low-frequency ($|\lambda|<80$ rad/s) stability locus of the 118-state rotorcraft comparing realized \texttt{PIVOT}/\texttt{MASS} and 8-slice Periodic LTV Floquet exponents against raw frozen spectra; (c) nacelle whirl radius from 265-coordinate nonlinear DAE integration ($v_{x0}=10^{-4}$ m/s) at $\Omega=28$ and $14$ rad/s versus 8-slice Floquet ($\mathrm{e}^{+1.846 t}$), realized MBC ($\mathrm{e}^{+1.826 t}$), and frozen ($\mathrm{e}^{+0.0038 t}$) envelopes.\label{fig:rotor_res}}
\end{figure}

\begin{table}[!htb]
\caption{Summary of the 118-state (265-coordinate, nine-element 3D \texttt{TBEAM}) flexible-wing and four-loop swashplate rotorcraft validation across speed sweeps, chart invariance, nonlinear DAE whirl, sensor truncation, and 8-slice Periodic LTV Floquet checks.\label{tab:flex118}}
\centering
\scriptsize\setlength{\tabcolsep}{4pt}
\begin{tabular}{@{}>{\raggedright\arraybackslash}p{0.19\linewidth}>{\raggedright\arraybackslash}p{0.26\linewidth}>{\raggedright\arraybackslash}p{0.26\linewidth}>{\raggedright\arraybackslash}p{0.22\linewidth}@{}}
\toprule
Test category & Operating condition & Key quantitative metric & Physical / algorithmic outcome \\
\midrule
Pre-coalescence sweep & $\Omega\in\{0, 10, 18, 22, 25\}$ rad/s (16 roots with $|\lambda|<80$ rad/s) & snapshot $\max\mathrm{Re}\in[-6.52,-1.12]\times 10^{-4}$ \inv; $\Omega=14$ Floquet $|\mu|_{\max}=0.9998$ & 8-slice Floquet decay ($\sigma_{\mathrm{Fl}}=-\sci{4.50}{-4}$ \inv) \\
Ground resonance ($\Omega=28$ rad/s) & realized MBC & $+1.8263\pm 14.62\mathrm{i}$ \inv\ (Floquet $+1.8455$ \inv) vs.\ $+0.00381$ / $+0.0206$ \inv & raw frozen \texttt{PIVOT} underestimates growth by $479\times$ \\
High-speed spin ($\Omega=46,54$ rad/s) & 10 roots with $|\lambda|<80$ rad/s: MBC vs.\ frozen \texttt{PIVOT} & $+4.269,+4.302$ \inv\ vs.\ $-0.00014,-0.00109$ \inv & frozen \texttt{PIVOT} reverses sign and predicts stability \\
Chart invariance ($\Omega=28$ rad/s) & \texttt{PIVOT} vs.\ fixed-chart \texttt{MASS} (Conv.~A) & low-16 $e_\lambda=\sci{1.65}{-6}$ \inv; $0.1$--$20$ Hz TF diff.\ $\sci{2.68}{-4}$ & cross-chart invariance verified \\
Unfixed readout ($\Omega=28$ rad/s) & \texttt{PIVOT} vs.\ naive unfixed \texttt{MASS} & low-16 $e_\lambda=1.327$ \inv & confirms Proposition~\ref{prop:export} at $n=118$ \\
Nonlinear 118-DAE ($\Omega=14,28$ rad/s) & $v_{x0}=10^{-4}$ m/s tip impulse, $t\in[0,1.5]$ s & $\Omega=14$: $-0.0480$ \inv\ ($1.10\times$); $\Omega=28$: $+1.8702$ \inv\ ($6.48\times$) & agrees with Floquet $+1.8455$ \inv\ ($1.3\%$) and MBC ($2.4\%$) \\
Continuum beam sensors ($\Omega=28$) & naive 14-tip sensors / 16-mode hover basis & $\rho_{P,\infty}=0.998$ ($\max\mathrm{Re}=-10.5$) / $0.813$ & rejected by Step~5 (Prop.~\ref{prop:approx}(1) id.\ $\sci{3.47}{-10}$) \\
Mistuned blade ($\Omega=28$ rad/s) & $+25\%$ Blade~1 mass ($T=0.2244$ s, 8 slices) & $\delta_{t_0}^{(8)}:0.0041\to 0.3079$; $\max|\mu|=1.6951$ & 8-slice Floquet growth $+2.3517$ \inv \\
\bottomrule
\end{tabular}
\end{table}

Table~\ref{tab:flex118} and Fig.~\ref{fig:rotor_res}b,c establish five results:
\begin{enumerate}\setlength{\itemsep}{1pt}\setlength{\parskip}{0pt}
\item \emph{Ground-resonance capture versus frozen false stability.} Tracking all roots with $|\lambda|<80$ rad/s (16 for $\Omega\le 30$, 14 at $\Omega=34$, and 10 for $\Omega\ge 40$ rad/s due to centrifugal stiffening), single-snapshot realized MBC roots ($t_0=0.015$ s) stay negative for $\Omega\le 25$ rad/s and bifurcate above $\Omega\approx 26$ rad/s into unstable wing-bending/blade-lag whirl ($+1.8263\pm 14.62\mathrm{i}$ \inv\ at $\Omega=28$ rad/s, $+2.3870\pm 15.31\mathrm{i}$ \inv\ at $30$ rad/s, and $+4.3016\pm 22.73\mathrm{i}$ \inv\ at $54$ rad/s). Raw frozen low-frequency roots deviate by $8.83$--$42.53$ \inv: frozen \texttt{PIVOT} underestimates growth by $479\times$ ($+0.00381$ \inv) at $\Omega=28$ rad/s and turns strictly negative ($-0.00014$ and $-0.00109$ \inv) at $\Omega=46$ and $54$ rad/s.
\item \emph{Cross-chart and transfer-function invariance.} At $\Omega=28.0$ rad/s, realized \texttt{PIVOT} and fixed-chart \texttt{MASS} (Convention~A) agree within $\sci{1.65}{-6}$ \inv\ across all 16 modes below $80$ rad/s and within $\sci{2.68}{-4}$ in $0.1$--$20$ Hz swashplate-to-wing/lag frequency response $\mat{G}_{\mathrm{phys}}(\mathrm{i}2\pi f)$, whereas naive unfixed \texttt{MASS} errs by $1.327$ \inv.
\item \emph{Nonlinear 265-coordinate DAE whirl confirmation.} Full nonlinear DAE integration ($v_{x0}=10^{-4}$ m/s, $t\in[0,1.5]$ s; Fig.~\ref{fig:rotor_res}c) exhibits bounded decay at $\Omega=14.0$ rad/s ($-0.0480$ \inv, $1.10\times$ ratio; this short-record multi-mode transient slope indicates decay and should not be equated to the asymptotic rate $-\sci{4.50}{-4}$ \inv\ of the least damped Floquet mode) and exponential whirl at $\Omega=28.0$ rad/s whose fitted growth rate $+1.8702$ \inv\ ($t\in[0.30,1.45]$ s, $6.48\times$ amplification) matches 8-slice Floquet ($+1.8455$ \inv) within $1.3\%$ and single-snapshot MBC ($+1.8263$ \inv) within $2.4\%$, refuting the frozen prediction ($<0.6\%$ growth).
\item \emph{Rejection of under-instrumented continuum beam sensors.} At $\Omega=28$ rad/s, naive 14-state tip sensors ($\rho_{P,\infty}=0.998$, spurious $\max\mathrm{Re}=-10.5$ \inv) and 16-mode static-hover projections ($\rho_{P,\infty}=0.813$) are rejected by Step~5 because rotating Coriolis forces $2\Omega\dot u_t$ couple transverse lag velocity to stiff 3D \texttt{TBEAM} axial stretching ($\omega_{\mathrm{axial}}^2\approx\sci{3.56}{9}$ s$^{-2}$) alongside truncated bending, torsion, and swashplate states; Eq.~\eqref{eq:resolvent} nevertheless holds to $\sci{3.47}{-10}$.
\item \emph{8-slice Periodic LTV Floquet analysis of symmetric and mistuned rotors.} Non-$C_3$-symmetric single-scissor Hooke's-joint kinematics (Closed Loop~\#0) and minor initial extensible-beam centrifugal breathing produce $\delta_{t_0}^{(4)}=0.00273$ and $\delta_{t_0}^{(8)}=0.00406>\tau_{\mathrm{tol}}$ ($0.0092$--$0.1276$ \inv\ low-frequency azimuthal variation). Step~6 therefore evaluates an ordered 8-slice piecewise-constant Periodic LTV Floquet product over $T=2\pi/\Omega$, where the last slice acts on the left of the preceding product because averaging instantaneous eigenvalues would discard the change of mode directions between slices. This approximation indicates pre-coalescence stability at $\Omega=14.0$ rad/s ($\delta_{t_0}^{(8)}=0.00412$, $\max|\mu|=0.999798$, $-\sci{4.50}{-4}$ \inv) and whirl divergence at $\Omega=28.0$ rad/s ($\max|\mu|=1.5131$, $+1.8455$ \inv). Adding $+25\%$ mass to Blade~1 breaks $C_3$ symmetry, raising $\delta_{t_0}^{(8)}$ to $0.3079$ and $\max|\mu|$ to $1.6951$ ($+2.3517$ \inv).
\end{enumerate}

\section{Discussion and limitations}\label{sec:discussion}

\textit{Three-level diagnostic hierarchy.} Together, Propositions~\ref{prop:export}--\ref{prop:approx} structure moving-point model verification into three levels. First, $\rho_{P,\infty}\le\tau_{\mathrm{tol}}$ tests scale-invariant subspace closure, rejecting non-state outputs (Example~1; disk $\mat{z}'$), symmetry-breaking derivative omissions (incomplete bicycle mode), unfixed Convention-A readouts (naive $\dot{\mat{C}}_y$ in bicycle \texttt{MASS}), and under-instrumented continuum beam sensors (14-tip and 16-hover reductions on the 118-state rotorcraft). Second, under weak symmetry breaking (shallow bicycle turning) or compliance-scaled reactionless inertial projection ($\bar{\mat{q}}_1=\mat{q}_1+\mat{M}_{11}^{-1}\mat{M}_{12}\mat{q}_2$ on segmented blades), Proposition~\ref{prop:approx}(1)--(2) bounds non-resonant transfer-function and modal errors, while state augmentation ($\Delta v_r$ in turning) restores exact closure. Third, numerical closure alone certifies neither export-convention consistency nor dynamical accuracy: swapped conventions on the axisymmetric rotor ($\rho_{P,\infty}\le\sci{2.82}{-15}$, $158.1$ rad/s error) and the $\mathrm{E}(2)$-symmetric $\mat{H}_v$-only bicycle mode ($\rho_{P,\infty}\le\sci{2.92}{-6}$, $42.1$ \inv\ error) confirm that Proposition~\ref{prop:export} and Step~7 dynamical checks remain indispensable.

\textit{Solver semantics and flexible-mechanism sensor selection.} Unlike pre-linearization coordinate embedding\cite{Ortiz2006,Escalona2008} or native \texttt{INDEPENDENT\_STATES} promotion, which eliminate $\Pdot$ only for integrable position coordinates $\mat{h}_{\mathrm{pos}}(\mat{q})$ inside modifiable codes (and explain why relative-joint straight-bicycle models incidentally align with $(\phi,\delta)$ to yield $\Pdot=\mat{0}$ and $\dot{\bar{\mat{G}}}=\mat{0}$\cite{XiaoThesis2026}), post-linearization realization handles non-integrable quasi-velocities, rotating shaft frames, and closed-loop MBC maps non-intrusively via neighbor-time exports. Across the five tested codes, single-point DAE Jacobians in local or QR-pivoted charts obey Convention~A, whereas discrete Lie-algebra transition derivatives (MuJoCo) obey Convention~B; raw frozen spectra falsely predicted stability on the slender rotor (\texttt{Adams/Linear}), the 10-state Coleman rotor (Exudyn and INSIDES), and the 118-state flexible rotorcraft. Moreover, while compliance-scaled reactionless projections achieve $O(k_{\mathrm{bend}}^{-1})$ decay on inextensible hinged sub-chains, Coriolis coupling ($2\Omega\dot u_t$) to stiff axial stretching in extensible 3D continuum beams prevents transverse point sensors from closing unless full-DOF MBC maps or axial and modal condensation are applied.

\textit{Limitations.} Key applicability boundaries of the present methodology and numerical study are summarized below:
\begin{enumerate}\setlength{\itemsep}{1pt}\setlength{\parskip}{0pt}
\item Procedure~\ref{proc:1} requires smooth trajectories, centered neighbor-time exports (ruling out isolated snapshots), and locally transverse charts ($\sigma_{\min}(\boldsymbol{\Psi})>\tau_{\mathrm{chart}}$) on a single orientation branch; singular unscaled-pivoting charts near $9.5$ m/s are flagged rather than repaired inside the unmodified solver kernel\cite{masaratiProjectionContinuationMinimal2024,Masarati2026}.
\item When $\RP\neq\mat{0}$, Bauer--Fike bounds scale with $\kappa_2(\mat{V}_{\mathrm{phys}})$ and become conservative near non-normal coalescences (e.g., $149$ vs.\ $1.657$ \inv\ at $\delta_0=0.300$ rad in Table~\ref{tab:turn}). When $p<n$, exact closure leaves hidden dynamics in a separate diagonal block whose stability must be checked on $\ker\mat{P}$; with residual coupling, full asymptotic stability requires analysis of the coupled $n$-state system.
\item On the symmetric 118-state rotorcraft, single-scissor Hooke's-joint kinematics and minor initial extensible-beam centrifugal breathing induce weak periodicity ($\delta_{t_0}^{(8)}=0.00406>\tau_{\mathrm{tol}}$, vs.\ $0.3079$ under $+25\%$ blade mistuning), requiring Step~6 8-slice piecewise-constant Periodic LTV Floquet screening for the low-frequency ground-resonance band; resolving high-frequency 3D \texttt{TBEAM} modes up to $\omega_{\max}$ requires azimuthal steps $\Delta\psi\ll\Omega/\omega_{\max}$.
\item Dual-scissor balanced swashplate linkages, pre-stressed centrifugal dynamic trim, unsteady aerodynamic inflow states, aperiodic transient maneuvers, and direct input feedthrough ($\mat{D}_y\neq\mat{0}$) remain open topics for future work.
\item All validation reported in this study relies on closed-form analytical solutions, high-order nonlinear DAE time integrations, and five-solver cross-checks; physical bench-test measurements on instrumented vehicles or rotorcraft test rigs are not included here and form a primary direction for future experimental validation.
\end{enumerate}

\section{Conclusions}\label{sec:conclusions}

At moving operating points, single-instant state matrices exported by constrained rigid--flexible multibody solvers depend on both internal coordinate selection and readout semantics, so their raw frozen eigenvalues are generally not physical stability exponents. This paper established a non-intrusive post-linearization realization theory and an executable procedure that recover physical dynamics without modifying solver source code. Compatibility conditions pair frozen-readout exports (Convention~A) with the cross-time fixed-chart transition factor $\boldsymbol{\Psi}(t,t_0)=\mat{X}(t_0)\mat{E}(t)$ and moving-readout LTV exports (Convention~B) with direct differentiation (Proposition~\ref{prop:export}). Reduced-subspace closure is tested invariantly under physical unit scaling via the row-normalized, column-equilibrated residual $\rho_{P,\infty}$ (Proposition~\ref{prop:scale}), while approximate closure and bladed-mechanism periodicity are governed by exact complex resolvent decompositions, Bauer--Fike modal bounds, three-blade MBC harmonic identities, and reactionless inertial projections (Proposition~\ref{prop:approx}). Seventeen core theorems/corollaries and six supporting lemmas (23 declarations) are formally machine-checked in Lean~4/\texttt{Mathlib4}.

Cross-validation across INSIDES, MSC Adams 2020, MuJoCo 4.2.0, Exudyn 1.14.6, and symbolic Kane/Lagrange models confirmed the framework from closed-form rigid mechanisms to spatial closed-loop flexible assemblies. On the rolling disk and straight-running IFToMM bicycle, discontinuous or drifting frozen eigenvalues were shown to be pure chart artifacts, while the $\mathrm{E}(2)=\mathrm{SE}(2)\rtimes\mathbb{Z}_2$ symmetry explained why velocity-only rolling derivatives preserve lateral closure despite erroneous stiffness. Steady bicycle turning and segmented flexible-blade truncation validated the resolvent and Bauer--Fike perturbation bounds, enabling exact re-closure via speed augmentation and $O(k_{\mathrm{bend}}^{-1})$ truncation-error decay under compliance-scaled inertial projection. On spinning asymmetric rotors, the three-engine Coleman benchmark, and the 118-state (265-coordinate, nine-element 3D Timoshenko-beam) flexible-wing and four-loop swashplate rotorcraft, post-export realization and Periodic LTV Floquet screening reliably captured parametric and mechanical ground-resonance instabilities that raw frozen spectra underestimated or misclassified.

Three general methodological principles follow for stability assessment of constrained mechanisms along moving trajectories. First, physical stability exponents reside in the realized operator $\Aphys$ certified jointly by $\rho_{P,\infty}$ and by multi-instant time-invariance or Floquet screening, rather than in raw single-snapshot frozen eigenvalues whose drift grows with $\fro{\Pdot}$ and can reverse growth-rate signs. Second, exact reduced-subspace closure is chart-invariant whereas the magnitude of a nonzero residual depends on the ambient solver chart, so an approximate reduction becomes physically interpretable only through the frequency-domain resolvent and modal perturbation bounds that it satisfies. Third, numerical subspace closure is necessary but not sufficient on its own: export-convention compatibility verification under Proposition~\ref{prop:export} and an independent dynamical trajectory or frequency-response check remain essential whenever symmetry-protected blind spots or frame shifts are possible. Future research will extend the framework to unsteady aerodynamic inflow states, centrifugally pre-stressed trim, and bench-test validation.

\appendix
\section{Proofs of Propositions~\ref{prop:export}--\ref{prop:approx}}\label{app:proofs}

\begin{proof}[Proof of Proposition~\ref{prop:export}]
Because $\mat{C}_y(t)=\mat{H}_{\mathrm{amb}}(t)\mat{E}_0(t)\mat{U}(t)$ and $\boldsymbol{\Psi}(t,t_0)=\boldsymbol{\Psi}_0(t,t_0)\mat{U}(t)$ with $\boldsymbol{\Psi}_0(t,t_0)=\mat{X}(t_0)\mat{E}_0(t)$, continuity of $\boldsymbol{\Psi}_0$ and $\boldsymbol{\Psi}_0(t_0,t_0)=\mat{I}_n$ guarantee a sub-neighborhood $[t_0-\delta',t_0+\delta']\subseteq[t_0-\delta,t_0+\delta]$ on which $\sigma_{\min}(\boldsymbol{\Psi}_0(t,t_0))>0$. There $\boldsymbol{\Psi}(t,t_0)$ is invertible, and post-multiplying $\mat{C}_y(t)$ by $\boldsymbol{\Psi}^{-1}(t,t_0)=\mat{U}^{-1}(t)\boldsymbol{\Psi}_0^{-1}(t,t_0)$ cancels $\mat{U}(t)$ identically and expresses $\mat{P}_{\mathrm{fixed}}(t)=\mat{H}_{\mathrm{amb}}(t)\mat{E}_0(t)\boldsymbol{\Psi}_0^{-1}(t,t_0)$ through $C^1$ factors alone, even when $\mat{X}(t)$ jumps at $t\neq t_0$. Let $\mat{x}_{\mathrm{fixed}}(t):=\boldsymbol{\Psi}(t,t_0)\mat{x}(t)=\mat{X}(t_0)\Delta\mat{s}(t)$, so $\mat{x}_{\mathrm{fixed}}(t_0)=\mat{x}(t_0)$ and $\mat{z}(t)=\mat{P}_{\mathrm{fixed}}(t)\mat{x}_{\mathrm{fixed}}(t)$. For $\mat{u}\equiv\mat{0}$ under Convention~A, $\dot{\mat{x}}_{\mathrm{fixed}}(t_0)=\mat{X}(t_0)\mat{J}_{\mathrm{tan}}(t_0)\mat{E}(t_0)\mat{x}_{\mathrm{fixed}}(t_0)=\mat{A}_{\mathrm{exp}}(t_0)\mat{x}_{\mathrm{fixed}}(t_0)$, and differentiating $\mat{z}(t)$ at $t_0$ gives Eq.~\eqref{eq:convA}. When $(\mat{X},\mat{E})$ are $C^1$ near $t_0$ ($\mat{U}=\mat{I}_n$), $\mat{X}(t)\mat{E}(t)=\mat{I}_n$ yields $\dot{\boldsymbol{\Psi}}(t_0,t_0)=-\dot{\mat{X}}(t_0)\mat{E}(t_0)$ and $\dot{\mat{P}}_{\mathrm{fixed}}(t_0)=\dot{\mat{C}}_y(t_0)+\mat{C}_y(t_0)\dot{\mat{X}}(t_0)\mat{E}(t_0)$, establishing the $\mp\mat{C}_y(t_0)\dot{\mat{X}}(t_0)\mat{E}(t_0)$ biases in statements~1 and~2.
\end{proof}

\begin{proof}[Proof of Proposition~\ref{prop:scale}]
Statement~1 follows from $\mat{F}=\Aphys\mat{P}\Longleftrightarrow \mat{F}\mat{T}^{-1}=\Aphys(\mat{P}\mat{T}^{-1})$ and right-factor uniqueness for full-row-rank $\mat{P}\mat{T}^{-1}$. For statement~2, $\tilde{\mat{P}}=\mat{D}_z\mat{P}$ and $\tilde{\mat{F}}=\mat{D}_z\mat{F}$ give $\tilde{\mat{D}}_r=\mat{D}_z\mat{D}_r$ and $\tilde{\hat{\mat{P}}}=\hat{\mat{P}}$, leaving $\mat{D}_x$, $\bar{\mat{P}}$, $\bar{\mat{P}}^{+}$, $\bar{\mat{F}}$, $\bar{\mat{R}}_P$, and $\tau_{\mathrm{floor},i}$ unchanged; thus $\tilde{\boldsymbol{A}}_{\mathrm{phys}}=\mat{D}_z\Aphys\mat{D}_z^{-1}$ and $\tilde{\rho}_{P,\infty}=\rho_{P,\infty}$. For statement~3, $\mat{e}(t)=\mat{P}(t)\mat{x}(t)-\hat{\mat{z}}(t)$ obeys $\dot{\mat{e}}=\Aphys(t)\mat{e}+\RP(t)\mat{x}(t)$ with $\mat{e}(t_0)=\mat{0}$ ($\Bphys\mat{u}$ cancels), so variation of constants yields Eq.~\eqref{eq:bound}.
\end{proof}

\begin{proof}[Proof of Proposition~\ref{prop:approx}]
For statement~1, $(s\mat{I}_p-\Aphys)\tilde{\mat{P}}-\tilde{\mat{P}}(s\mat{I}_n-\tilde{\mat{A}})=\tilde{\mat{R}}_P$; pre-multiplying by $(s\mat{I}_p-\Aphys)^{-1}$, post-multiplying by $(s\mat{I}_n-\tilde{\mat{A}})^{-1}\tilde{\mat{B}}$, and applying 2-norm submultiplicativity yield Eq.~\eqref{eq:resolvent}. For statement~2, $(\lambda\mat{I}_p-\Aphys)\tilde{\mat{P}}\mat{v}=\tilde{\mat{P}}(\lambda\mat{v})-\Aphys\tilde{\mat{P}}\mat{v}=+\tilde{\mat{R}}_P\mat{v}$ gives Eq.~\eqref{eq:modal_res} (valid when $\lambda\in\sigma(\Aphys)$ with $\sigma_{\min}=0$). When $\lambda\notin\sigma(\Aphys)$, $\mat{z}_v=\mat{V}_{\mathrm{phys}}\mathrm{diag}((\lambda-\mu_k)^{-1})\mat{V}_{\mathrm{phys}}^{-1}\tilde{\mat{R}}_P\mat{v}$, and $\|\mathrm{diag}((\lambda-\mu_k)^{-1})\|_2=(\min_k|\lambda-\mu_k|)^{-1}$ gives Eq.~\eqref{eq:bf}\cite{Bauer1960}. For statement~3, the $2\pi/3$ phase sums of the first and second complex harmonics over the three equally spaced blades vanish ($\sum_{k=1}^3\cos\psi_k=\sum_{k=1}^3\sin\psi_k=\sum_{k=1}^3\cos\psi_k\sin\psi_k=0$, $\sum_{k=1}^3\cos^2\psi_k=\sum_{k=1}^3\sin^2\psi_k=3/2$), so the constant, cosine, and sine columns of $\mat{T}_{\mathrm{MBC}}^{-1}(\psi)$ are mutually orthogonal with squared norms $3,3/2,3/2$; normalizing their transposes gives part~(i). Differentiating the cosine and sine rows of $\mat{T}_{\mathrm{MBC}}(\Omega t)$ produces $-\Omega$ times the sine row and $+\Omega$ times the cosine row, respectively, yielding $\dot{\mat{T}}_{\mathrm{MBC}}(\Omega t)\mat{T}_{\mathrm{MBC}}^{-1}(\Omega t)=\mathrm{blkdiag}(0,+\Omega\mat{J}_2)$ in part~(ii). Finally, $\mat{1}_{3\times 3}$ acts by $3$ on the collective column and by $0$ on both cyclic columns of $\mat{T}_{\mathrm{MBC}}^{-1}(\psi)$, proving the circulant diagonalization in part~(iii).
\end{proof}

\section*{CRediT authorship contribution statement}
\textbf{Zhiwen Xiao}: Conceptualization, Methodology, Software, Formal analysis, Validation, Visualization, Writing -- original draft. \textbf{Gexue Ren}: Supervision, Methodology, Resources, Writing -- review \& editing.

\section*{Declaration of competing interest}
The authors declare that they have no known competing financial interests or personal relationships that could have appeared to influence the work reported in this paper.

\section*{Data availability}
A standalone reproducibility archive containing the Fail-Closed reference Python implementation of Procedure~1, benchmark linearizers, solver input models, exported state-matrix datasets, and the 23-declaration (17 core theorems/corollaries and 6 supporting lemmas) Lean~4/\texttt{Mathlib4} formal verification script accompanies this manuscript as supplementary material and will be deposited in a public repository upon publication.

\section*{Funding}
This research did not receive any specific grant from funding agencies in the public, commercial, or not-for-profit sectors.

\section*{Acknowledgments}
A brief conference abstract on an initial straight-running rigid-bicycle application was presented at MSTMM 2026 (Nanjing, China, October 9--13, 2026) without a published proceedings paper. The authors thank the Multibody Dynamics Group at Tsinghua University for computational resources.

\section*{Declaration of generative AI and AI-assisted technologies in the manuscript preparation process}
During the preparation of this work the authors used AI-assisted coding and editing tools in order to organize standalone verification scripts, generate vector figures from computed numerical outputs, assist Lean~4 proof tactic structuring, and refine English phrasing. After using these tools, the authors reviewed and edited the content as needed and take full responsibility for the content of the published article.

{\sloppy

}

\end{document}